\documentclass[10pt,twocolumn,letterpaper]{article}
\usepackage[pagenumbers]{cvpr}
\usepackage{array,tabularx}
\usepackage{listings}
\usepackage{placeins}
\usepackage{microtype}
\newcolumntype{Y}{>{\raggedright\arraybackslash}X}
\newcolumntype{C}{>{\centering\arraybackslash}X}
\definecolor{cvprblue}{rgb}{0.21,0.49,0.74}
\usepackage[breaklinks,colorlinks,allcolors=cvprblue]{hyperref}
\title{SemBrick: Brick-Level Semantic Grounding for Editable LEGO Assemblies}
\author{Dengcheng Tang\qquad Daqiang Guo\\
The Hong Kong University of Science and Technology (Guangzhou)}

\hypersetup{pdfauthor={Dengcheng Tang and Daqiang Guo},pdftitle={SemBrick: Brick-Level Semantic Grounding for Editable LEGO Assemblies},pdfsubject={Preprint}}

\begin{document}
\twocolumn[{
\renewcommand\twocolumn[1][]{#1}
\maketitle
\begin{center}
\captionsetup{hypcap=false}
\includegraphics[width=\textwidth]{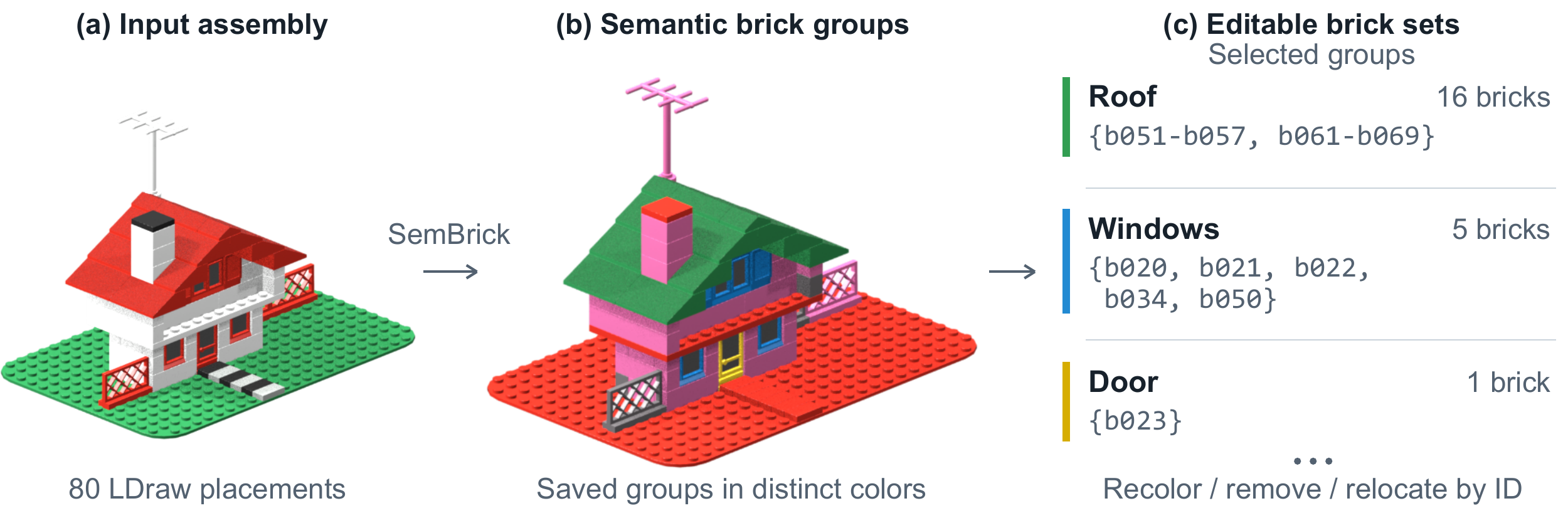}
\captionof{figure}{\textbf{From semantic parts to editable brick sets.} (a) An 80-brick assembly and (b) its saved whole-model grouping, visualized by recoloring source placements. (c) Selected groups and their memberships, with additional groups indicated by the ellipsis; consecutive IDs are abbreviated as ranges. This archived example illustrates the output interface and is separate from the name-free Anchor GT evaluation in Section~\ref{sec:benchmark}.}
\label{fig:teaser}
\end{center}
\begin{minipage}{\textwidth}
\begin{abstract}
Editing a LEGO assembly by language requires identifying the individual bricks that realize the requested part. A plausible image region is insufficient: selecting an extra brick changes the object, while missing a target leaves an incomplete edit. We introduce SemBrick, a framework that grounds free-form part queries in the persistent brick identities of an existing assembly. Its central design is to expose exact assembly structure through a language-readable interface. Brick Text Encoding (BTE) describes brick geometry, contact and support relations, and structural candidates with executable selectors. A vision-language model chooses semantically relevant candidates; validation and graph execution resolve its plan into reproducible brick-ID sets. We evaluate on a fixed test split of Anchor GT containing 6,144 queries across 1,425 LDraw assemblies. SemBrick obtains 0.6552 Macro IoU and 0.4989 exact-match accuracy under the name-free, query-level protocol. Controlled comparisons support visual evidence and record organization, while the subsequent processing chain improves aggregate brick-level F1. The resulting groups support recoloring, removal, and relocation directly in the source assembly.
\end{abstract}

\end{minipage}
\vspace{1em}
}]
\section{Introduction}
\label{sec:introduction}

Consider editing the chalet in Figure~\ref{fig:teaser}: recoloring its 16-brick roof requires selecting those placements while preserving the windows and walls. The figure links saved roof, window, and door groups to explicit ID lists; the ellipsis denotes further groups. Recognizing the building or locating its visible roof is only part of the problem. The operation must address the corresponding elements in the assembly file, including each placement that belongs to the requested group. A missed brick leaves the edit incomplete; an extra brick changes an unrelated part. We study this interface between semantic intent and discrete structure: given an existing LEGO assembly and a free-form part query, return the exact set of brick identities to which an operation should apply.

Open-vocabulary perception provides several ways to localize language in images and 3D scenes. Text-conditioned masks, language-aligned point features, and region proposals support flexible queries without a fixed label set~\cite{luddecke2022clipseg,peng2023openscene,takmaz2023openmask3d,lee2025mosaic3d}. Part-level methods further recover fine-grained regions on objects~\cite{liu2023partslip,umam2024partdistill,ma2025find3d}. Applying these routes to an assembly requires associating the predicted region with its constituent bricks. Visibility, occlusion, and the boundary between adjacent pieces can make that association ambiguous: a region that looks appropriate in one view need not identify the complete editable set. The target of our task is therefore the membership of existing instances, evaluated in the source representation.

LEGO files offer an unusual advantage for this task. LDraw and MPD explicitly record individual placements, their part identifiers, colors, and transforms~\cite{ldraw2012format}; geometry and assembly relations can be computed from these records. The instances do not need to be detected again. What remains unknown is which of them jointly realize a query such as a window band, rotor, or landing skid. Raw placement lines preserve identity but present a language model with long lists of low-level records. Our design is to organize these records into structural evidence and executable candidates, so that semantic selection and exact membership computation have distinct responsibilities.

We introduce SemBrick, a framework for brick-level semantic grounding in editable LEGO assemblies. Brick Text Encoding (BTE) summarizes per-brick attributes, spatial structure, contact and support relations, and category-agnostic candidate groups. Each candidate has a stable reference, an evidence description, and a selector that operates on the original brick graph. A vision-language model uses the query, an overview image, and BTE to select candidates or specify selectors. Validation and deterministic execution then produce brick-ID sets that can be traced back to the source file. This separation makes the output reproducible for a fixed plan; semantic correctness still depends on the available candidates and the planner's selection.

We evaluate this design on a fixed test split of Anchor GT: 6,144 human-audited queries over 1,425 assemblies from the LDraw Official Model Repository (OMR). The benchmark measures query-level anchor groups, rather than an exhaustive semantic decomposition of each model. We compare projection-based pipelines, direct raw-ID VLM prompting, and model-matched SemBrick variants. SemBrick improves set-level grounding over the five current external pipelines; controlled comparisons support visual evidence and record organization, while the subsequent processing chain improves aggregate brick-level F1. Together, the representation, executable grounding interface, and query-level evaluation establish a way to connect open-ended part descriptions to the exact components of an editable assembly.

\section{Related work}

\paragraph{Language-grounded 3D and part understanding.}
Image--text pretraining enables open-vocabulary localization through dense image features and promptable masks~\cite{radford2021clip,li2022lseg,xu2022groupvit,zhou2022maskclip,xu2023odise,cho2024catseg,zou2023seem}. In 3D, language can be aligned with points~\cite{peng2023openscene,ding2023pla,yang2024regionplc}, proposed instance masks~\cite{takmaz2023openmask3d,nguyen2024open3dis}, rendered views~\cite{huang2024openins3d}, maps~\cite{jatavallabhula2023conceptfusion}, or neural fields~\cite{kerr2023lerf,cen2023sa3d}. Mosaic3D studies the data and model interfaces for open-vocabulary 3D segmentation~\cite{lee2025mosaic3d}. At the part level, PartNet provides hierarchical annotations~\cite{mo2019partnet}, while PartSLIP, SATR, PartDistill, and Find3D extend part localization through visual or language supervision~\cite{liu2023partslip,abdelreheem2023satr,umam2024partdistill,ma2025find3d}. Fun3DU connects language interpretation to fine-grained functional targets in scenes~\cite{corsetti2025fun3du}. These works motivate flexible semantic queries; SemBrick grounds such queries in the persistent instances already present in a symbolic assembly, with no mask-to-instance association in its final execution stage.

\paragraph{Structured objects and editable parts.}
Hierarchical graphs, part sequences, and shape programs provide structure for composing and editing 3D objects~\cite{mo2019structurenet,wu2020pqnet,jones2020shapeassembly}. PartGen recovers meaningful, complete parts from unstructured assets and demonstrates their use in part editing~\cite{chen2025partgen}. In a LEGO assembly, the elementary components and their transforms are already specified; the missing information is their semantic grouping. Accordingly, SemBrick preserves the existing geometry and identities, and computes memberships that can be reused by file-level operations. Editing serves as a downstream use of grounded groups, rather than requiring a generative reconstruction of the object.

\paragraph{LEGO modeling and generation.}
Computational LEGO design has been studied through geometric optimization~\cite{testuz2013bricksculptures,luo2015legolization}, specialized constructions~\cite{zhou2023legosketchart,ge2024legofigurines,ge2024legomicrobuildings}, sequential and hierarchical assembly models~\cite{chung2021brickbybrick,guo2024treesba}, and image- or text-conditioned generation~\cite{ge2025legomaker,pun2025brickgpt}. Visual instruction interpretation and robotic construction further connect discrete assembly models with physical operations~\cite{wang2022legomanual,zhou2022brickyourself,nagele2020legobot}. These systems concern the creation or assembly of brick structures. SemBrick operates on existing LDraw/MPD models~\cite{ldraw2012format,ldraw2023omr}, exposing their structure as evidence for semantic selection and retaining their original placements as the units of execution.

\begin{figure*}[t]
\centering
\includegraphics[width=\textwidth]{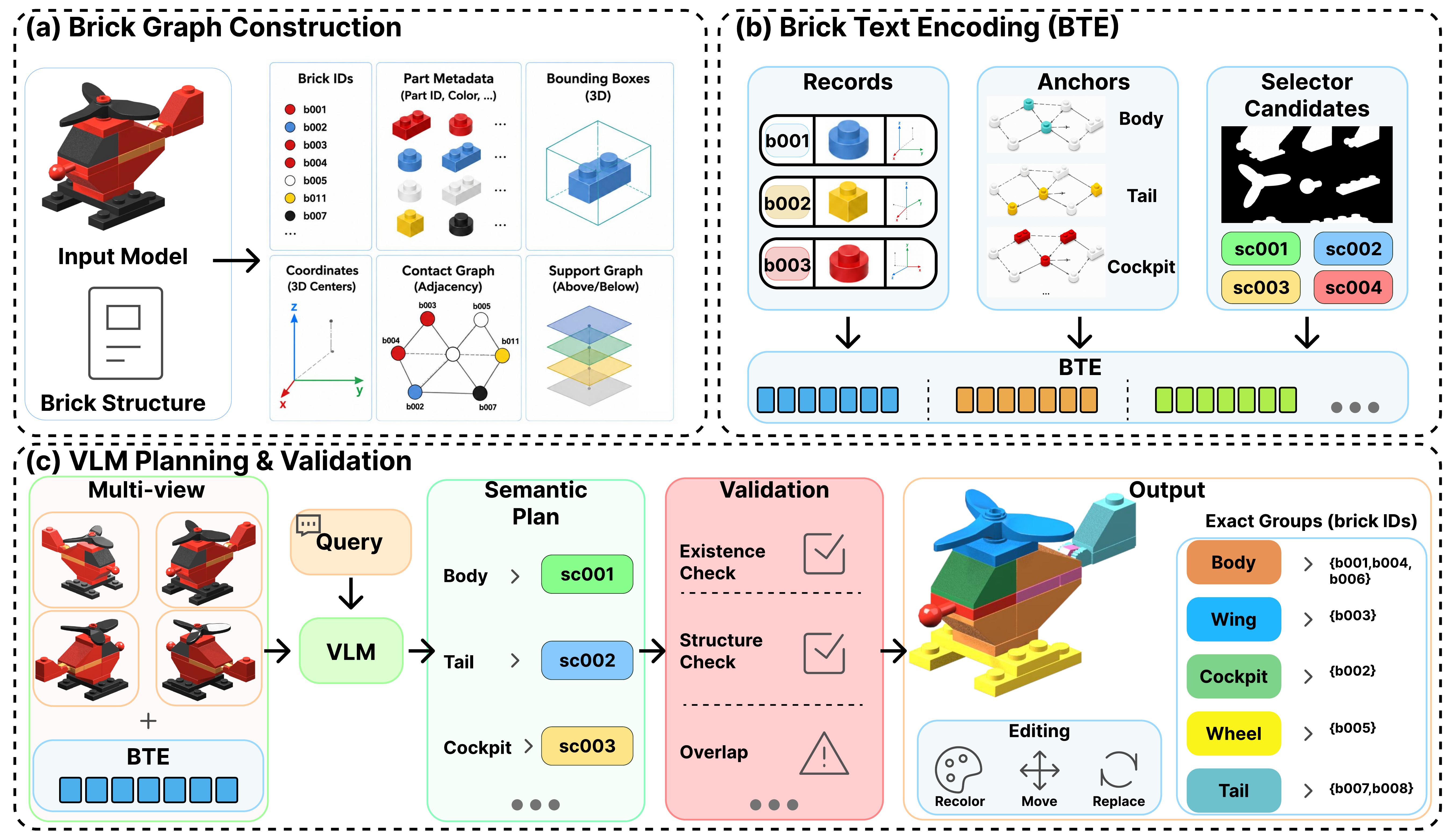}
\caption{\textbf{From assembly structure to executable groups.} (a) Parsing recovers brick records and contact/support graphs. (b) BTE organizes records, structural anchors, and selector candidates. (c) Planning, validation, and execution produce brick-ID sets. Anchor names and short ID lists are illustrative annotations, not prediction-time semantic metadata or measured outputs. The view thumbnails and editing icons illustrate options: SemBrick uses one overview image; editing examples use the operations shown in Figure~\ref{fig:application}.}
\label{fig:method}
\end{figure*}

\section{SemBrick}
\label{sec:method}

\subsection{Task and overview}
An assembly is represented as \(A=(B,G)\), where \(B=\{b_i\}_{i=1}^{N}\) contains brick placements and \(G\) records their relations. Each placement has a persistent ID, a raw LDraw part identifier, color, transform, bounding box, and center. Let \(V\) be the set of its brick IDs. Given a free-form query \(q\), the grounding target is a set \(S_q\subseteq V\). For a plan containing multiple semantic groups, the output is \(Y=\{(\ell_k,S_k)\}_{k=1}^{K}\), where \(\ell_k\) is a free-form label. Our quantitative evaluation scores individual query sets; it does not assume a unique exhaustive grouping of the assembly.

Figure~\ref{fig:method} summarizes graph construction, evidence encoding, and planning with execution. Panel (a) parses brick records and their contact/support graph. Panel (b) organizes records, anchors, and selector candidates into BTE. Panel (c) uses the query, one overview image, and BTE to form a plan, then validates and executes it on the same assembly records. The image supplies appearance and context to the planner; membership is computed from the symbolic records. This design separates errors in semantic choice from errors in copying or resolving brick identities.

\subsection{Structural evidence and executable candidates}
\paragraph{Assembly evidence.}
The parser recursively recovers brick placements from LDraw/MPD files and derives spatial bounds, layers, connected components, and exposed surfaces. The graph \(G=(V,E_c,E_s)\) contains contact edges \(E_c\) between adjacent parsed brick regions, and directed support edges \(E_s\) with vertical adjacency and overlapping footprints. These relations are geometric proxies, not verified physical connections. These computations describe the assembly without assigning labels such as \emph{roof} or \emph{rotor}; a connected component is evidence about a group, not a semantic annotation of it.

\paragraph{Brick Text Encoding.}
BTE serializes the evidence as \(\mathcal{Z}=\Phi(A)=(\mathcal{R},\mathcal{H},\mathcal{C})\), where \(\mathcal{R}\) contains brick records, \(\mathcal{H}\) contains structural summaries and anchors, and \(\mathcal{C}\) is the candidate bank. Records retain stable IDs and summarize raw part IDs, colors, coordinates, boxes, and graph relations. The summaries describe layer counts, component sizes, repeated part/color clusters, contact neighborhoods, and support dependencies. This combination lets the planner relate a candidate to both its constituent bricks and its position in the assembly, instead of interpreting each placement line in isolation.

\paragraph{Candidate interface.}
Each candidate \(c_j\in\mathcal{C}\) is stored as \((r_j,e_j,\sigma_j)\), where \(r_j\) is a reference, \(e_j\) describes structural evidence, and \(\sigma_j\) is an executable selector. Candidate families include part-ID and part-ID/color clusters, connected regions, surfaces and panels, support chains, appendages, and spatial groups. They are constructed from assembly facts rather than a list of target part names. The same bank can therefore be reused for different queries on an assembly. A free-form query is not restricted to a fixed semantic taxonomy, but successful grounding still requires a suitable selection to be expressible through the available candidates and selector rules.

\subsection{Semantic selection over structural evidence}
We use Qwen3-VL-8B~\cite{bai2025qwen3vl} to produce a plan \(P=\Pi_{\theta}(q,\mathcal{I},\mathcal{Z})\), where \(\mathcal{I}\) denotes the overview image. The plan associates a semantic target with one or more candidate references or selector specifications. A reference retains the association between the evidence card shown to the model and the selector stored by the system. The model can therefore select a group without reproducing its complete ID list. The selector language expresses spatial, part, color, contact, support, and Boolean constraints; the executor, rather than the model's textual description, determines which instances satisfy them.

\paragraph{A concrete grounding trace.}
The supplementary walkthrough contains a 15-brick assembly with 81 structural candidates, of which a fixed structural ordering presents 16 cards to the planner. For the query referring to the dark transparent sloped panel at the front cockpit, the recorded plan selects \texttt{sc021}. This reference resolves to a selector over raw part ID \texttt{3039.dat} and color \texttt{47}, which returns \texttt{b011}. The VLM supplies the semantic choice; the stored predicate supplies the membership. These counts describe this walkthrough, not a fixed candidate count or retrieval budget for every benchmark assembly.

\paragraph{Prediction input boundary.}
BTE includes raw part identifiers and geometric records, but excludes part-catalog titles and descriptions, model titles, filenames, MPD \texttt{FILE} and submodel names, \texttt{STEP} labels, source comments, GT labels, and GT memberships. The supplied semantic query remains part of the input. Candidate references are opaque handles such as \texttt{sc021}. Section~\ref{sec:benchmark} distinguishes these prediction inputs from the metadata used to construct Anchor GT.

\subsection{Validation and deterministic execution}
Validation reports missing references, malformed or duplicate selectors, zero-match or overly broad groups, and ordering conflicts. Accepted specifications are evaluated over the brick records and graph used to build BTE. For the selector specification \(\Omega_k\) associated with a target, execution returns
\begin{equation}
\label{eq:execution}
\widehat{S}_k=\mathcal{E}_A(\Omega_k),\qquad \widehat{S}_k\subseteq V.
\end{equation}
Resolving a reference recovers its stored predicate before evaluating spatial and graph constraints. For a fixed assembly and plan, this computation returns the same brick set. It does not make an incorrect semantic selection correct, and the validation record exposes problematic plans instead of treating a plausible explanation as a successful grounding.

When a plan contains overlapping groups, an order \(\pi\) places narrow details before broad groups and assigns
\begin{equation}
\label{eq:assignment}
S_{\pi(k)}=\widehat{S}_{\pi(k)}\setminus\bigcup_{t<k}S_{\pi(t)}.
\end{equation}
Bricks not claimed by an accepted group may remain unassigned. The system saves the plan, validation results, and final memberships, allowing a changed placement to be traced to its semantic target and selection rule. Recoloring, removal, and relocation consume these IDs directly; they do not infer a second selection from the rendered result.

\section{Experiments}
\label{sec:experiments}

Our evaluation asks whether language can be grounded in exact brick sets, which parts of the SemBrick interface account for the observed gains, and how the resulting sets support editing. We first define the benchmark and the inputs available to each method, then examine set-level accuracy, execution errors, and the model-matched ablation. Qualitative comparisons and editing examples connect these measurements to visible changes in the assembly.

\begin{figure*}[t]
\centering
\includegraphics[width=\textwidth]{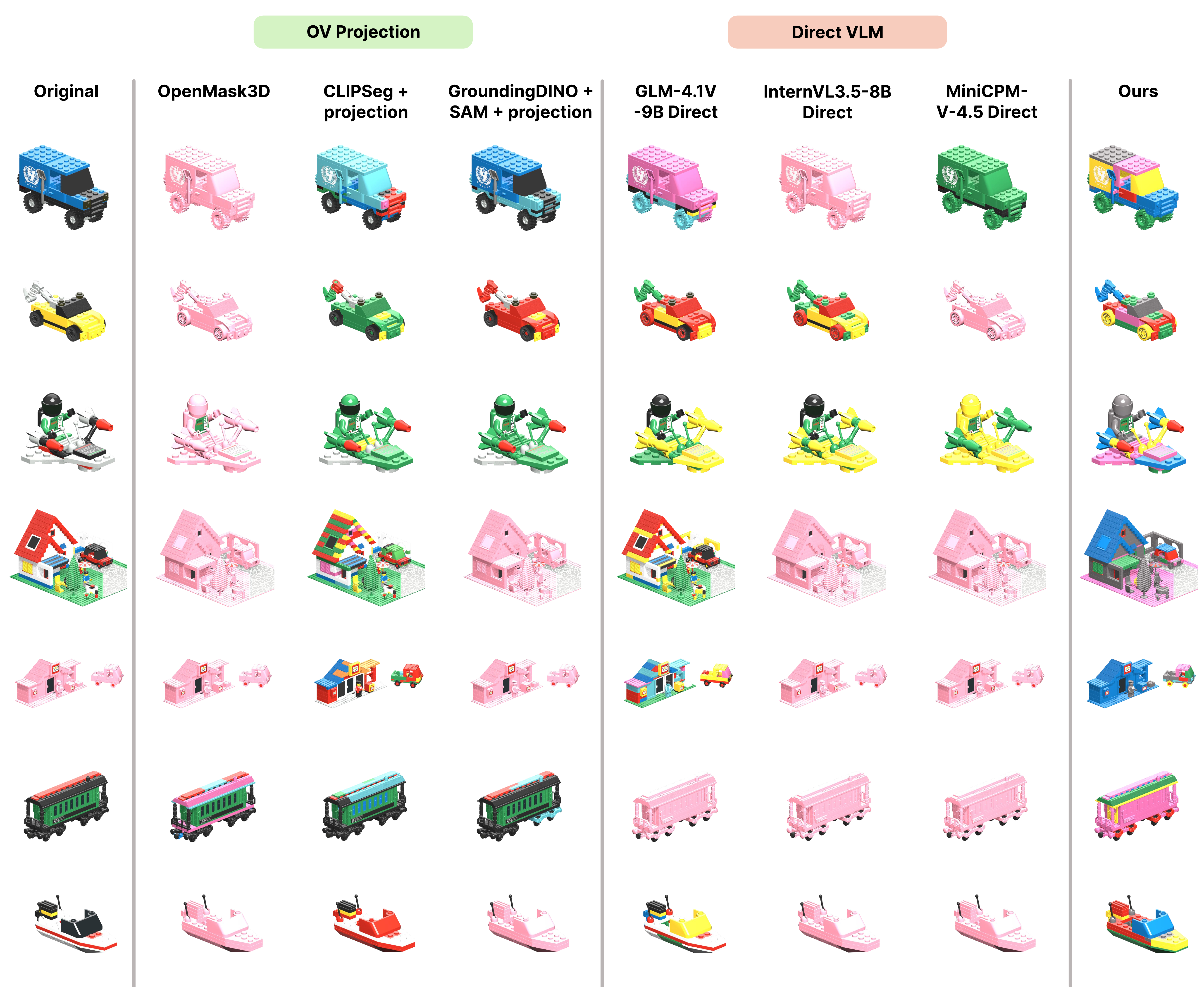}
\caption{\textbf{How grounding errors affect an assembly.} Each predicted group is recolored in the source file and rendered with the same preset. Rows show OMR assemblies; columns compare projection pipelines, direct raw-ID VLMs, and SemBrick. The column labeled OpenMask3D denotes our OpenMask3D-style baseline. These archived qualitative runs illustrate selection errors; the current test results are reported separately in Table~\ref{tab:main_results}.}
\label{fig:qualitative_comparison}
\end{figure*}

\subsection{Benchmark and comparison protocol}
\label{sec:benchmark}

\paragraph{Anchor GT.}
Anchor GT contains 7,401 human-audited query groups from 1,735 OMR assemblies~\cite{ldraw2023omr}. Annotation starts from part-title cues, followed by inspection of raw multi-view renders and structural evidence; GT membership is independent of method predictions. Table~\ref{tab:gt_stats} describes the full benchmark. We fix a model-level split of 310 development models (1,257 queries) and 1,425 test models (6,144 queries). Every query is an open-ended natural-language request; the 13 recurring categories organize the GT annotations for reporting. The test anchors cover 9.43\% of canonical LDraw references; they do not exhaustively label each assembly.

\begin{table}[t]
\caption{Statistics of Anchor GT, comprising 7,401 human-audited query-level semantic groups from 1,735 OMR assemblies. Brick counts denote canonical LDraw references, with anchor coverage deduplicated within each model. The benchmark is query-level rather than an exhaustive labeling of every structural brick.}
\label{tab:gt_stats}
\centering
\small
\setlength{\tabcolsep}{4pt}
\begin{tabular}{lr}
\toprule
Statistic & Value \\
\midrule
Models & 1,735 \\
Semantic anchor groups & 7,401 \\
Parsed bricks & 1,250,161 \\
Anchor bricks & 115,476 \\
Anchor brick coverage & 9.24\% \\
\bottomrule
\end{tabular}

\end{table}

\begin{table*}[t]
\caption{\textbf{Exact brick-set grounding on Anchor GT.} Current runs use 6,144 test queries; the two historical rows are documented in the supplement. Inputs follow Section~\ref{sec:benchmark}. Higher is better except for Empty and Invalid.}
\label{tab:main_results}
\centering
\small
\setlength{\tabcolsep}{2.5pt}
\begin{tabular}{@{}p{2.1in}rrrrrrrr@{}}
\toprule
Method & Cov. & M-IoU & M-F1 & Micro F1 & S@0.5 & Exact & Empty & Invalid \\
\midrule
\multicolumn{9}{@{}l}{\textit{External open-vocabulary projection}} \\
CLIPSeg + brick projection & 1.0000 & 0.0709 & 0.1145 & 0.0752 & 0.0171 & 0.0008 & 0.1206 & 0.0000 \\
GroundingDINO + SAM + brick projection & 1.0000 & 0.0753 & 0.1189 & 0.0630 & 0.0260 & 0.0011 & 0.0133 & 0.0000 \\
OpenMask3D-style + brick projection & 1.0000 & 0.0700 & 0.1137 & 0.0477 & 0.0161 & 0.0005 & 0.0000 & 0.0000 \\
\midrule
\multicolumn{9}{@{}l}{\textit{Direct VLM raw-ID grounding}} \\
Qwen3-VL-8B Direct & 1.0000 & 0.0012 & 0.0020 & 0.0112 & 0.0002 & 0.0000 & 0.9909 & 0.0000 \\
InternVL3.5-8B Direct & 1.0000 & 0.0252 & 0.0399 & 0.0814 & 0.0060 & 0.0015 & 0.6536 & 0.1377 \\
MiniCPM-V-4.5 Direct & 1.0000 & 0.0128 & 0.0190 & 0.0356 & 0.0062 & 0.0004 & 0.7931 & 0.1985 \\
GLM-4.1V-9B Direct & 1.0000 & 0.0258 & 0.0389 & 0.0599 & 0.0108 & 0.0016 & 0.6194 & 0.0009 \\
\midrule
\multicolumn{9}{@{}l}{\textit{Ours}} \\
Full SemBrick & 1.0000 & 0.6552 & 0.6966 & 0.3845 & 0.6727 & 0.4989 & 0.0633 & 0.0000 \\
\bottomrule
\end{tabular}
\end{table*}

\begin{table*}[t]
\caption{\textbf{Ablation study with Qwen3-VL-8B.} A varies visual evidence, record organization, and evidence composition; B compares grounding interfaces and Full SemBrick.}
\label{tab:ablation_results}
\centering
\small
\setlength{\tabcolsep}{2.5pt}
\begin{tabular}{@{}p{2.1in}rrrrrrrr@{}}
\toprule
Method & Cov. & M-IoU & M-F1 & Micro F1 & S@0.5 & Exact & Empty & Invalid \\
\midrule
\multicolumn{9}{@{}l}{\textit{A. Input-evidence ablations}} \\
Full SemBrick w/o image & 1.0000 & 0.5351 & 0.5764 & 0.2986 & 0.5538 & 0.3885 & 0.1998 & 0.0000 \\
Full SemBrick with plain records & 1.0000 & 0.5961 & 0.6376 & 0.4121 & 0.6082 & 0.4451 & 0.1176 & 0.0000 \\
\addlinespace[2pt]
Raw Records & 1.0000 & 0.4855 & 0.5489 & 0.3337 & 0.4939 & 0.2619 & 0.2064 & 0.0000 \\
BTE Records Only & 1.0000 & 0.1662 & 0.2160 & 0.1018 & 0.1432 & 0.0555 & 0.2997 & 0.0000 \\
BTE Records + Candidates & 1.0000 & 0.5874 & 0.6370 & 0.3168 & 0.6027 & 0.4107 & 0.1354 & 0.0000 \\
\midrule
\multicolumn{9}{@{}l}{\textit{B. Component and pipeline comparisons}} \\
Qwen3-VL-8B Direct & 1.0000 & 0.0057 & 0.0086 & 0.0157 & 0.0023 & 0.0001 & 0.7431 & 0.7162 \\
Qwen + image, no BTE & 0.9996 & 0.0227 & 0.0355 & 0.0742 & 0.0059 & 0.0011 & 0.7979 & 0.0000 \\
Full SemBrick & 1.0000 & 0.6556 & 0.7001 & 0.4362 & 0.6770 & 0.4872 & 0.0610 & 0.0000 \\
\bottomrule
\end{tabular}
\par\smallskip
\begin{minipage}{\textwidth}\footnotesize
Full and its two input ablations use the main protocol on 901 queries; the three evidence-composition rows use a separate factor protocol on the same queries. Invalid is measured per query for these rows and per returned ID for Direct and no BTE, which retain the original 7,401-query results. The combined evidence condition is not Full; cross-protocol differences are not component gains.
\end{minipage}
\end{table*}

\paragraph{Annotation versus prediction.}
Official titles and derived aliases remain on the annotation side; prediction uses the public query and name-free fields in Section~\ref{sec:method}. Candidate construction does not read GT labels, GT-filtered aliases, or catalog-title tokens. Input routes and evaluation settings are frozen for the reported runs. The underlying Anchor GT was used in earlier work, so this split is not a retrospective blind evaluation. The supplementary material specifies the split, query protocol, and input controls.

\paragraph{Compared methods.}
Projection baselines use CLIPSeg~\cite{luddecke2022clipseg}, GroundingDINO with SAM~\cite{liu2024groundingdino,kirillov2023sam}, and an OpenMask3D-style route~\cite{takmaz2023openmask3d}. They receive five colored orthographic views and the query, with view-to-brick associations recovering IDs. Our OpenMask3D-style implementation uses structural proposals and CLIP-L/14, without the official Mask3D proposals or checkpoint. Direct Qwen3-VL-8B, InternVL3.5-8B, MiniCPM-V-4.5, and GLM-4.1V-9B-Thinking~\cite{bai2025qwen3vl,wang2025internvl35,yu2025minicpmv45,glmvteam2025glm41v} receive an overview, query, and ID-prefixed placement lines. They return IDs without BTE or candidates; SemBrick uses Qwen3-VL-8B with the structural interface. These are system comparisons with different evidence and compute budgets; MiniCPM and GLM are historical references. Table~\ref{tab:ablation_results} provides controlled within-backbone comparisons, with full settings in the supplement.

\paragraph{Metrics.}
For valid predicted set \(\widehat{S}_q\) and GT set \(S_q\), IoU and F1 measure set overlap. Macro scores weight queries equally; Micro F1 aggregates brick-level TP, FP, and FN counts. Success@0.5 requires IoU at least 0.5, whereas Exact requires identical sets. Coverage counts returned records, including failure records; Empty counts queries without valid predicted IDs, and current Invalid counts queries containing any illegal ID. Missing or failed outputs remain in the evaluation denominator as empty predictions. The supplement identifies the historical rows and their earlier Invalid definition.

\subsection{Exact brick-set grounding}

On the 6,144-query test split, Full SemBrick reaches 0.6552 Macro IoU, 0.6966 Macro F1, and 0.4989 Exact (Table~\ref{tab:main_results}). Projection baselines obtain 0.0700--0.0753 Macro IoU, while direct Qwen and InternVL obtain 0.0012 and 0.0252. Full scores higher on all five set-quality metrics than these five current baselines. Its 0.6727 Success@0.5 exceeds Exact, distinguishing substantial overlap from a completely correct edit set. The results support the structural grounding interface under the declared system inputs.

Legal output and correct grounding are distinct. Projection methods have zero Invalid but low overlap, while direct Qwen returns empty valid sets for 99.09\% of queries despite zero Invalid. Direct InternVL has 65.36\% Empty and 13.77\% query-level Invalid. Full yields 6.33\% Empty and zero Invalid; candidate references avoid copying full membership lists. Empty responses alone do not identify whether a failure arose in semantic selection, generation, or parsing.

SemBrick's Micro F1 of 0.3845 remains below its Macro F1 of 0.6966. These metrics weight errors differently, so query-average performance does not imply uniformly accurate aggregate membership. Reporting both retains sensitivity to errors involving larger sets.

\begin{figure}[t]
\centering
\includegraphics[width=\columnwidth]{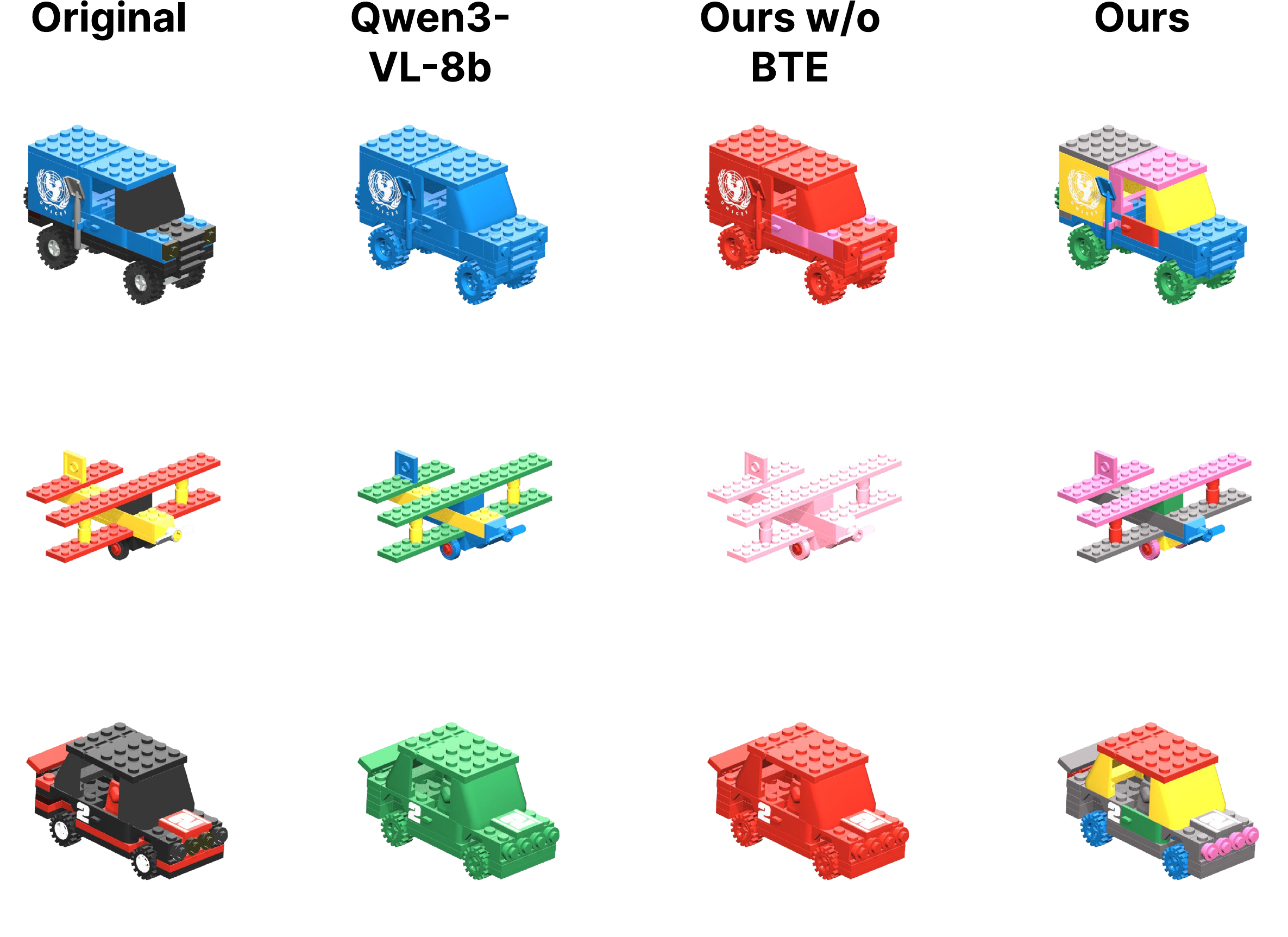}
\caption{\textbf{Grounding with and without the structural interface.} Archived runs show the original assembly, direct Qwen3-VL-8B, SemBrick without BTE, and Full SemBrick under the recoloring protocol of Figure~\ref{fig:qualitative_comparison}. The Direct and no-BTE settings correspond to the original-protocol references in Table~\ref{tab:ablation_results}; these images are separate from the current test runs.}
\label{fig:ablation}
\end{figure}

\begin{figure*}[t]
\centering
\includegraphics[width=\textwidth]{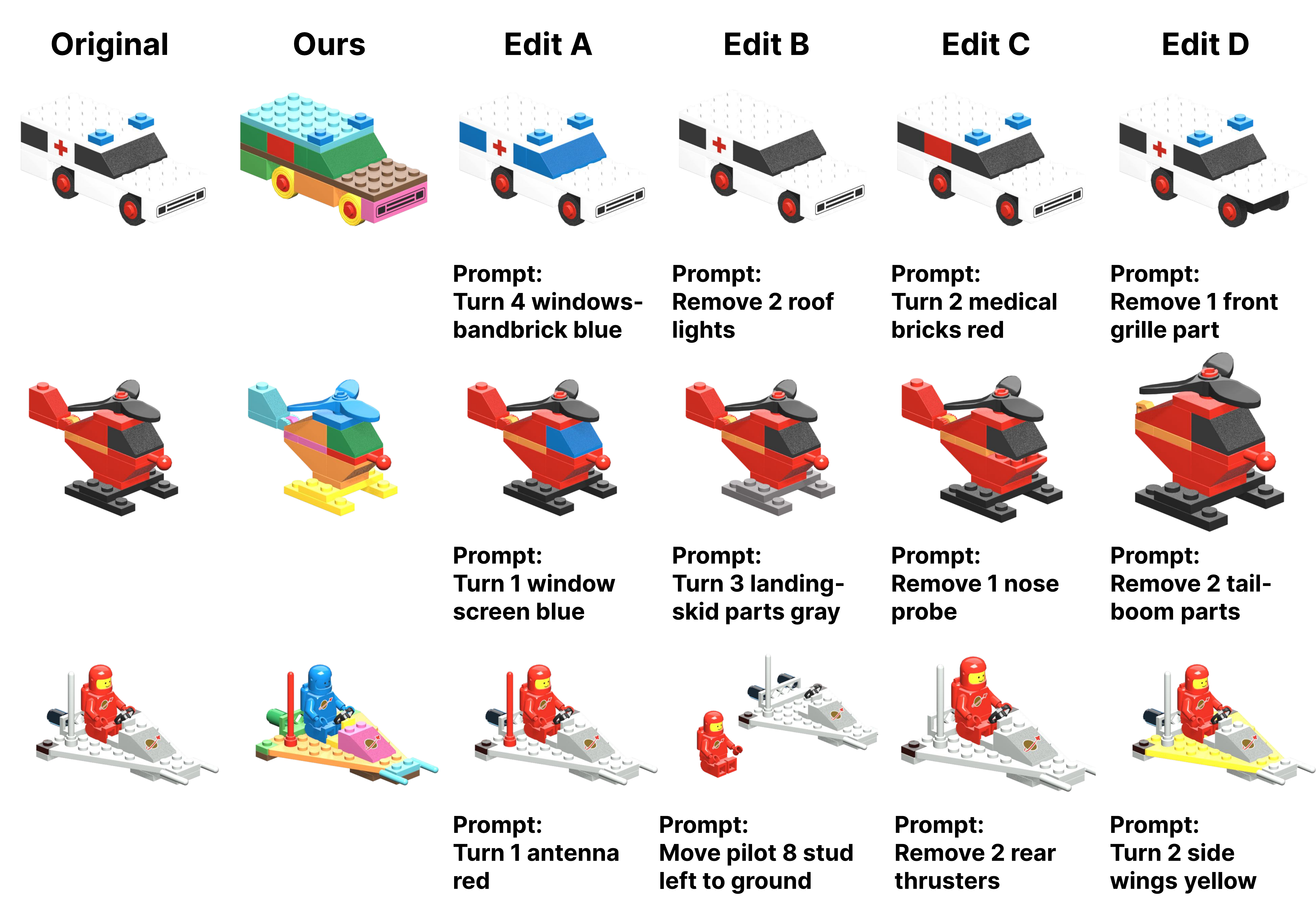}
\caption{\textbf{Grounded groups as editing handles.} The first two columns show the original assembly and its semantic groups; subsequent columns show file-level recoloring, removal, and relocation. Each operation consumes the selected brick IDs and is rendered with the same preset. These examples demonstrate how groups are used, rather than constituting a separate quantitative benchmark of editing success.}
\label{fig:application}
\end{figure*}

\begin{table}[t]
\caption{\textbf{Candidate expressiveness under ground-truth-guided selection.} Oracle rows use GT for exact offline selection from Full SemBrick's initial-planning candidate pools, restricted to unions of at most one, two, or three. This measures expressiveness, not inference performance; final Full SemBrick is a reference on the same 901 queries.}
\label{tab:candidate_oracle}
\centering
\small
\setlength{\tabcolsep}{2.5pt}
\begin{tabularx}{\columnwidth}{@{}Yrrr@{}}
\toprule
Setting & M-IoU & M-F1 & Exact \\
\midrule
Single-candidate Oracle & 0.8054 & 0.8519 & 569/901 (63.15\%) \\
Oracle: union of $\leq 2$ candidates & 0.8641 & 0.8960 & 651/901 (72.25\%) \\
Oracle: union of $\leq 3$ candidates & 0.8776 & 0.9066 & 663/901 (73.58\%) \\
\midrule
Full SemBrick & 0.6556 & 0.7001 & 439/901 (48.72\%) \\
\bottomrule
\end{tabularx}
\end{table}

\subsection{What do BTE and execution contribute?}
\label{sec:ablation}

Table~\ref{tab:ablation_results} separates input-evidence ablations (A) from pipeline comparisons (B), all using Qwen3-VL-8B. The image and plain-record controls share 901 queries with Full from 200 test models, selected by fixed hash and public size/input-route strata. The three evidence-composition rows use a separate factor protocol; Direct and no BTE retain their original 7,401-query protocol, with details and complete controls in the table note and supplement.

In A, removing images reduces Macro IoU from Full's 0.6556 to 0.5351. Serializing the same fields as plain records reduces it to 0.5961, supporting record organization. Both model-cluster confidence intervals exclude zero; the record control changes organization and token length together. The complete evidence-composition study in the supplement shows that adding records to candidates is not monotonically beneficial.

In B, Direct returns raw IDs from the image and placement lines; no BTE retains the image and raw attributes while removing BTE and candidates. These archived pipeline comparisons do not isolate component gains against the current Full row.

Separately, the paired full-test stages in the supplement raise Micro F1 from 0.2014 to 0.3845, while Macro IoU changes from 0.6570 to 0.6552. This measures the full continuation from saved initial responses, including possible repair calls, rather than an isolated graph component.

Figure~\ref{fig:ablation} contrasts archived Direct, no-BTE, and Full outputs on two vehicles and an aircraft. Direct can leave vehicles unchanged and no BTE recolors broad regions, while Full separates smaller groups. These qualitative examples are separate from the current Table~\ref{tab:ablation_results} scores.

\paragraph{Candidate expressiveness.}
\label{sec:candidate-expressiveness}
Table~\ref{tab:candidate_oracle} evaluates Full SemBrick's frozen initial-planning candidate pools on the same 901-query subset: GT-guided offline selection exactly maximizes IoU over bounded candidate unions using safe pruning and exhaustive search. A single-candidate oracle obtains 0.8054 Macro IoU and 63.15\% Exact; unions of up to two candidates reach 0.8641 and 72.25\%, and up to three reach 0.8776 and 73.58\%. Final Full SemBrick obtains 0.6556 Macro IoU and 48.72\% Exact on these same queries. Simple unions from the initial pools can represent a substantial fraction of annotated groups, while final grounding remains challenging. Unlike Table~\ref{tab:ablation_results}'s input ablations, this analysis measures expressiveness; the gap does not isolate VLM selection errors from later repair with additional candidates, DSL expressiveness, parsing, or execution. The search excludes candidates outside the initial pools, larger unions, and selectors beyond candidate unions, so it is not a formal upper bound on Full SemBrick; protocol details are in the supplement.

\subsection{Visual inspection and file-level editing}

Figure~\ref{fig:qualitative_comparison} renders predicted groups by changing their colors in the source file. In the vehicle rows, broad projected regions spread across neighboring pieces, whereas some direct raw-ID outputs leave the assembly largely unchanged or select fragmented groups. In the building and train rows, the comparison highlights the distinction between visually adjacent surfaces and separate editable components. These views make missed or extraneous visible selections easy to inspect. They do not establish the correctness of hidden memberships, which is assessed by the brick-ID comparison.

Figure~\ref{fig:application} shows what the returned groups enable. Recoloring changes the color field of selected placements; removal deletes those placements; relocation applies a common rigid translation while preserving the group's relative configuration. The ambulance examples target its window band, roof lights, medical-cross bricks, and front grille. The aircraft and space-vehicle rows include appendage removal and moving the 11-placement pilot group eight studs left onto the ground. Each result is a modified assembly file that can be parsed and rendered again. The supplementary material provides the commands, changed-placement counts, and an execution trace.

\section{Limitations}

Anchor GT concentrates on recurring, auditable semantic anchors and covers only a subset of the bricks in each assembly. Performance on these queries does not establish exhaustive semantic grouping or generalization to arbitrary functional descriptions. Candidate families based on part IDs, colors, and geometry may align particularly well with title-derived anchors, even when names are excluded from prediction inputs. Supplementary controlled comparisons also show that evidence combinations need not improve accuracy monotonically and that several local module gains remain unresolved. Broader annotations and larger controlled evaluations can clarify these effects.

The method assumes a parseable symbolic assembly and available part geometry. Large assemblies expand the BTE records and candidate bank, increasing context length and planning cost; the supplementary run costs do not isolate this scaling quantitatively. Deterministic execution makes a fixed selection reproducible, but cannot recover a semantic target absent from the available evidence or repair a wrong interpretation on its own. The editing examples demonstrate source-file operations, without establishing general physical feasibility or a complete editing-success rate.

\section{Conclusion}

SemBrick connects free-form part queries to the persistent brick identities of an editable LEGO assembly. BTE and executable candidates expose structural evidence to a VLM, while validation and graph execution compute traceable memberships. Anchor GT results support this interface for query-level grounding, and the returned IDs can be reused directly for recoloring, removal, and relocation. The oracle quantifies restricted expressiveness of the initial candidate interface; broader semantic targets and the separate effects of structural evidence and execution require further matched evaluation.
\label{sec:conclusion-end}

\FloatBarrier
\clearpage
\section*{LLM Usage Statement}
Qwen3-VL-8B is used as the semantic planner in SemBrick. Qwen3-VL-8B, InternVL3.5-8B, MiniCPM-V-4.5, and GLM-4.1V-9B-Thinking are used in the comparative experiments described in the paper. OpenAI Codex assisted with manuscript drafting, editing and restructuring, literature and review-feedback analysis, code development, annotation, and manuscript preparation. The first figure was composed from existing assembly renderings with Codex-assisted layout; the other figures were prepared manually by the authors. The authors are responsible for the manuscript, annotations, implementation, and reported results.

{
  \small
  \bibliographystyle{ieeenat_fullname}
  \bibliography{references}
}

\clearpage
\setcounter{section}{0}
\setcounter{subsection}{0}
\setcounter{figure}{0}
\setcounter{table}{0}
\setcounter{equation}{0}
\renewcommand{\thesection}{S\arabic{section}}
\renewcommand{\thesubsection}{\thesection.\arabic{subsection}}
\renewcommand{\thetable}{S\arabic{table}}
\renewcommand{\thefigure}{S\arabic{figure}}
\renewcommand{\theequation}{S\arabic{equation}}
\renewcommand{\theHsection}{supp.\arabic{section}}
\renewcommand{\theHtable}{supp.\arabic{table}}
\renewcommand{\theHfigure}{supp.\arabic{figure}}
\renewcommand{\theHequation}{supp.\arabic{equation}}
\twocolumn[\begin{center}\Large\bfseries Supplementary Material\end{center}\vspace{1em}]
\section{Anchor GT}

\subsection{Source and scope}

Anchor GT is constructed from LDraw/MPD assemblies in the LDraw Official Model Repository (OMR). Each file is recursively parsed and flattened into brick instances. A stable ID such as \texttt{b001} is assigned to each instance and retained through prediction, evaluation, recoloring, and editing.

Anchor GT records recurring, auditable semantic parts as query-to-brick sets. Each target is checked in the original assembly; the annotations are query-level rather than an exhaustive partition of every brick.

\subsection{Construction and human audit}

Official OMR part-title cues are used to mine annotation candidates. The candidate categories are wheel/tire, hinge, axle, minifigure body part, window/windscreen, wing/tail/fin, door/hatch, light/lamp, gear, weapon/tool, seat, propeller/rotor, and track/tread.

\begin{figure*}[htbp]
\centering
\includegraphics[width=\textwidth]{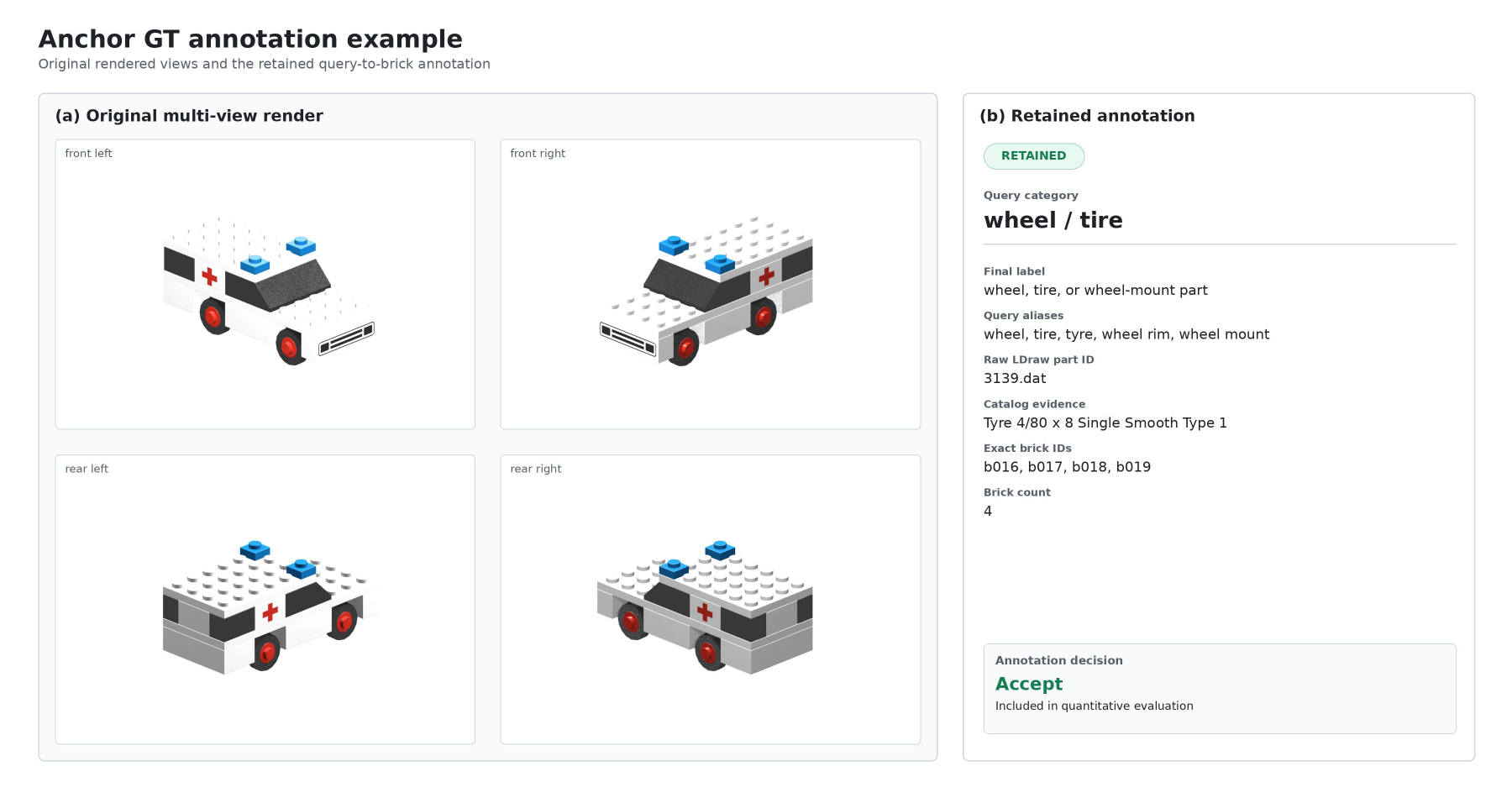}
\caption{Anchor GT annotation interface. The interface places the original multi-view rendering beside the proposed semantic anchor and its brick-instance record so that the final query-to-brick set can be checked against the source assembly.}
\label{fig:anchor-gt-annotation}
\end{figure*}

For each candidate, the annotation interface (Figure~\ref{fig:anchor-gt-annotation}) displays:

\begin{itemize}
  \item the original multi-view rendering of the assembly;
  \item the proposed semantic label;
  \item the corresponding brick IDs and raw LDraw part IDs; and
  \item the annotation evidence associated with the proposal.
\end{itemize}

A proposal is retained only when the label and the brick instances form a suitable query-level target. Ambiguous or incorrect proposals are rejected or corrected before the dataset is frozen. SemBrick predictions, external baseline outputs, graph expansion, MPD submodel names, and recolored prediction images are not used to determine GT membership.

The construction pass scans 1,821 OMR models. Anchor GT retains 1,735 models; 83 scanned models contain no retained group, and three do not have the required original rendering.

\subsection{Dataset statistics}

\begin{table}[t]
\caption{Anchor GT dataset statistics.}
\label{tab:dataset-stats}

\centering
\small
\begin{tabular}{lr}
\toprule
Statistic & Value \\
\midrule
OMR models scanned & 1,821 \\
Models retained & 1,735 \\
Semantic queries & 7,401 \\
Parsed bricks in retained models & 1,250,161 \\
Unique bricks covered by at least one query & 115,476 \\
Anchor brick coverage & 9.24\% \\
Models with at least two queries & 1,547 \\
Models with at least three queries & 1,271 \\
\bottomrule
\end{tabular}

\end{table}

\begin{table}[t]
\caption{Distribution of Anchor GT queries by category.}
\label{tab:query-categories}

\centering
\small

\begin{tabular}{lr}
\toprule
Query category & Queries \\
\midrule
wheel / tire & 1,217 \\
hinge & 918 \\
axle & 843 \\
minifigure body part & 728 \\
window / windscreen & 665 \\
wing / tail / fin & 623 \\
door / hatch & 605 \\
light / lamp & 594 \\
gear & 368 \\
weapon / tool & 269 \\
seat & 261 \\
propeller / rotor & 228 \\
track / tread & 82 \\
\bottomrule
\end{tabular}

\end{table}

The parsed and anchor counts use canonical LDraw references. Anchor coverage counts references once per model, even when they occur in several queries; it is not the sum of query-set sizes. A canonical reference is not necessarily a physically independent brick.

\subsection{Development, test, and controlled subsets}
\label{sec:split-details}

The evaluation fixes a model-level split of the existing Anchor GT annotations: 310 development models with 1,257 queries and 1,425 test models with 6,144 queries, from a total of 1,735 models and 7,401 queries. Anchor GT was also used in earlier experiments; this split is fixed for the reported runs rather than a retrospectively blind test.

\begin{table}[t]
\caption{Scope of the current test and controlled subset. Coverage uses unique anchor references within each model.}
\label{tab:test-scope}
\centering\small
\setlength{\tabcolsep}{3pt}
\begin{tabular}{@{}lrr@{}}
\toprule
Statistic & Test & Subset \\
\midrule
Models & 1,425 & 200 \\
Queries & 6,144 & 901 \\
Parsed references & 951,056 & 279,601 \\
Anchor references & 89,656 & 13,933 \\
Anchor coverage & 9.43\% & 4.98\% \\
\bottomrule
\end{tabular}
\end{table}

The controlled subset contains 200 test models and all their 901 queries. Selection uses fixed hashing and stratification on public model size and input route, retaining one representative per identified near-duplicate group, independently of test scores. Table~\ref{tab:test-scope} reports its statistics separately because its size distribution and anchor coverage differ from the full test set.

\begin{table*}[t]
\caption{Query counts by GT annotation category in the test and module-analysis subsets. All queries are open-ended natural-language requests; category labels organize annotation statistics.}
\label{tab:test-categories}
\centering\small
\begin{tabularx}{\textwidth}{@{}lYrr@{}}
\toprule
Category ID & Annotation category & Test & Subset \\
\midrule
axle & Axles & 700 & 96 \\
door\_hatch & Doors and hatches & 514 & 75 \\
gear & Gears & 304 & 41 \\
hinge & Hinges & 752 & 111 \\
light\_lamp & Lights and lamps & 497 & 70 \\
minifig\_bodypart & Minifigure body parts & 595 & 99 \\
propeller\_rotor & Propellers and rotors & 197 & 27 \\
seat & Seats & 225 & 39 \\
track\_tread & Tracks and treads & 59 & 9 \\
weapon\_tool & Weapons and tools & 221 & 43 \\
wheel\_tire & Wheels and tires & 1012 & 139 \\
window\_windscreen & Windows and windscreens & 561 & 73 \\
wing\_tail\_fin & Wings, tails and fins & 507 & 79 \\
\midrule
Total & & 6,144 & 901 \\
\bottomrule
\end{tabularx}
\end{table*}

Every query is expressed in open-ended natural language. Table~\ref{tab:test-categories} summarizes the 13 GT annotation categories and corresponding query counts in the test and controlled subsets. These categories organize annotation statistics and do not prescribe a fixed query template.

\subsection{Annotation record}

The shortened record below shows the fields used by the evaluator. Annotation evidence remains in the dataset record for provenance but is not serialized into method inputs.

\begin{lstlisting}
{
  "model_id": "10001-1_...",
  "group_id": "axle",
  "label": "axle part",
  "query_aliases": ["axle", "axle pin"],
  "brick_ids": ["b107", "b109", "b117", "b118", "..."],
  "part_evidence": [{
    "part_id": "2878.dat",
    "brick_ids": ["b107", "b109", "..."]
  }],
  "audit": {
    "decision": "accept",
    "eval_include": true
  }
}
\end{lstlisting}

\subsection{Evaluator check}

Before method evaluation, the evaluator is run with each GT brick set supplied as its prediction. All 7,401 query keys are recovered, and Macro IoU, Macro F1, Micro F1, Success@0.5, and Exact are all \texttt{1.0000}; Empty and Invalid are \texttt{0.0000}. This checks query lookup, brick-ID normalization, and set-score consistency.

\section{Method implementation details}
\label{sec:supp-method}

\subsection{Annotation and inference fields}

Anchor GT construction and method inference use the fields summarized below. The semantic query defines the requested part, while annotation metadata and GT membership are used only for dataset construction and evaluation.

\begin{table*}[htbp]
\caption{Information available during annotation and inference.}
\label{tab:input-fields}
\centering
\small
\begin{tabularx}{\textwidth}{@{}YCCCC@{}}
\toprule
Information & Anchor GT construction & SemBrick & Direct VLM raw-ID grounding & Projection baselines \\
\midrule
Evaluator-supplied semantic query & Yes & Yes & Yes & Yes \\
Rendered views & Audit reference & Yes & Yes & Yes \\
Raw LDraw part IDs, colors, and transforms & Yes & Yes & Yes & Projection / proposal geometry \\
BTE geometry and graph records & No & Yes & No & No \\
Selector candidates and references & No & Yes & No & No \\
Official OMR part-title cues & Yes & No & No & No \\
GT brick membership & Yes & No & No & No \\
OMR model titles, source filenames, MPD names, and comments & Provenance only & No & No & No \\
\bottomrule
\end{tabularx}

\end{table*}

At inference, BTE is built from raw LDraw part IDs, color codes, transforms, coordinates, bounding boxes, exposed faces, and contact and support relations. Structural anchors and selector candidates are generated from these assembly facts. Part-catalog descriptions, OMR model titles, filenames, \texttt{FILE} and submodel names, \texttt{STEP} labels, source comments, GT labels, and GT brick sets are not serialized as prediction inputs. These exclusions apply to Full and all current controls; the controlled input changes are specified in Section~\ref{sec:controlled-design}.

The projection pipelines use assembly geometry for view-to-brick maps; the OpenMask3D-style adaptation also forms structural proposals from this geometry (Section~\ref{sec:projection-baselines}). GT-guided oracle analysis is an offline evaluation, separate from these prediction inputs.

\subsection{Brick graph construction}

For an assembly \(A=(B,G)\), each brick record stores its stable ID, raw LDraw part ID, color, transform, axis-aligned bounding box, center, and footprint. The graph \(G=(V,E_c,E_s)\) contains contact edges \(E_c\) and directed support edges \(E_s\). Connected components, spatial layers, exposed surfaces, contact neighborhoods, and support dependencies are derived from the same parsed assembly.

In the provided implementation, contact edges join face-adjacent cells in the parsed brick representation. Support edges require overlapping footprints and vertical adjacency, directed from the lower to the upper brick. These relations are geometric proxies rather than exact mesh contacts or verified physical connections; they do not assign semantic labels.

\subsection{Brick Text Encoding}

Brick Text Encoding (BTE) serializes the assembly as \(Z=\Phi(A)=(R,H,C)\), where \(R\) contains compact brick records, \(H\) contains structural anchors, and \(C\) contains selector candidates. Per-brick fields include ID, raw LDraw part ID, color, center, bounding box, connected-component rank, contact degree, support relations, and exposed faces. Assembly summaries include model bounds, layer counts, component sizes, repeated part/color clusters, and graph statistics.

The following excerpt is taken from the method walkthrough used in Section~\ref{sec:walkthrough}:

\begin{lstlisting}
ASSEMBLY anon_case_03
num_bricks = 15
bounds = x[-4, 0], y[0, 7], z[-3, 6]
graph_edges = {contact: 25, support: 9}
connected_components = 4, sizes = [9, 4, 1, 1]

BRICK b011
  part_id = 3039.dat
  color = 47
  center = (-1, 4.5, -1)
  bbox = x[-2, -1], y[4, 4], z[-2, -1]
  component_rank = 1, degree = 3
  contact_neighbors = [b010, b014, b015]
  exposed_faces = {+x:2, -x:2, +y:4, -y:4, +z:0, -z:2}
\end{lstlisting}

\subsection{Candidate-constrained semantic planning}

Candidate construction is performed once for each assembly. Candidate families include part-ID and part-ID/color clusters, connected components and connected splits, adjacent or symmetric combinations, horizontal surfaces and surface stacks, vertical panels, support chains, appendages, bridges, and spatial regions. Each candidate is stored as

\begin{equation}
\label{eq:supp-1}
c_j=(r_j,e_j,\sigma_j),
\end{equation}

where \(r_j\) is a reference such as \texttt{sc021}, \(e_j\) summarizes its structural evidence, and \(\sigma_j\) is its executable selector. The candidate bank is reused for different queries on the same assembly.

The planner receives the query, rendered view, BTE, and candidate evidence. It returns a semantic label and one or more candidate references or selector rules. The planner does not enumerate the candidate's resolved membership when a reference is used; the stored selector is evaluated against the parsed assembly in the execution stage.

\subsection{Validation and graph-grounded execution}

Validation checks missing candidate references, malformed or duplicate selectors, zero-match groups, broad selections, and ordering conflicts. Accepted specifications are then evaluated over the same brick records and graph used to construct BTE. For a selector specification \(\Omega_k\), execution returns

\begin{equation}
\label{eq:supp-2}
\widehat{S}_k=E_A(\Omega_k), \qquad \widehat{S}_k\subseteq V.
\end{equation}

Candidate references are resolved before selector evaluation. Spatial, part, color, contact, support, and Boolean constraints are applied to brick instances. When accepted groups overlap, the assignment order places narrow detail groups before broad groups and removes already assigned bricks from later groups. Unassigned bricks may remain outside the predicted semantic groups. For fixed assembly records and a fixed planner specification, candidate resolution and graph execution return the same brick sets.

\subsection{BTE, candidate selection, and execution example}
\label{sec:walkthrough}

\begin{figure*}[htbp]
\centering
\includegraphics[width=\textwidth]{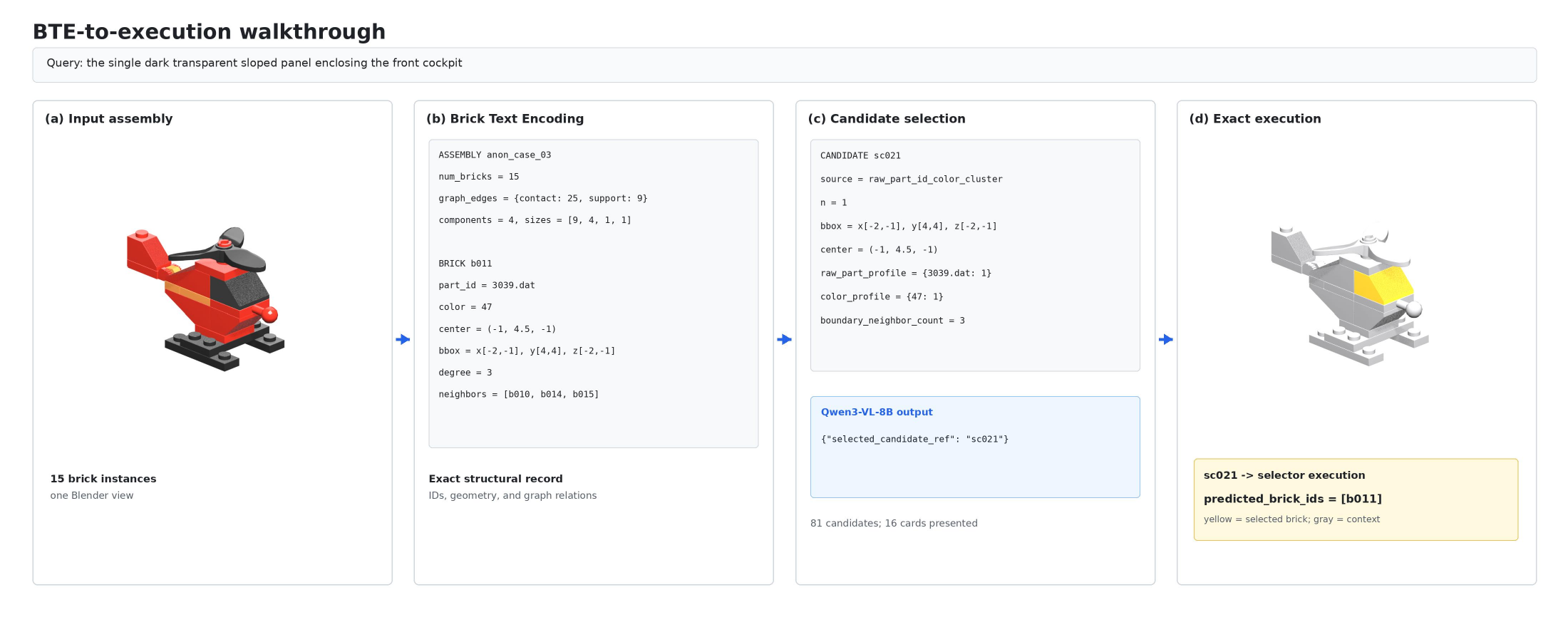}
\caption{BTE-to-execution walkthrough. The figure pairs the input view with the final assignment rendering for \texttt{b011}, and lists the BTE record, selected candidate reference, resolved selector, and output brick ID.}
\label{fig:bte-execution-walkthrough}
\end{figure*}

The example assembly contains 15 bricks and produces 81 structural candidates. A fixed structural ordering presents 16 candidate cards to Qwen3-VL-8B. The selected card is abbreviated below:

\begin{lstlisting}
CANDIDATE sc021
  source = raw_part_id_color_cluster
  n = 1
  bbox = x[-2, -1], y[4, 4], z[-2, -1]
  center = (-1, 4.5, -1)
  raw_part_profile = {3039.dat: 1}
  color_profile = {47: 1}
  boundary_neighbor_count = 3
\end{lstlisting}

The input query is:

\begin{lstlisting}
the single dark transparent sloped panel enclosing the front cockpit
\end{lstlisting}

For this fixed walkthrough, the recorded planner output selects:

\begin{lstlisting}
{
  "selected_candidate_ref": "sc021"
}
\end{lstlisting}

The stored candidate is then resolved and executed:

\begin{lstlisting}
sc021
  -> all(part_id_in=[3039.dat], color_in=[47])
  -> predicted_brick_ids = [b011]
\end{lstlisting}

The validator reports no missing reference, malformed selector, duplicate selector, broad selection, or empty group for this example. Figure~\ref{fig:bte-execution-walkthrough} links this execution trace to the input view and final assignment.

\section{Experimental protocol}

\subsection{Frozen inference and comparison scope}
\label{sec:frozen-protocol}

Full SemBrick uses Qwen3-VL-8B with BF16 and native batch size one. The main protocol allows an initial generation of at most 700 tokens, at most one 700-token JSON retry, and at most one 520-token repair call. Input routes are frozen and inputs are not implicitly truncated. GT-filtered aliases, model titles, source filenames, and catalog names or titles are excluded. The independent evidence-composition experiment uses its own frozen factor protocol and is kept separate from the main protocol.

Hardware, software versions, scheduling, and recorded execution costs are detailed in Section~\ref{sec:computational-resources}.

External methods retain their frozen native interfaces and configurations. Images, structural evidence, context, and compute budgets differ across systems. Main-paper Table~2 is therefore a system comparison under stated inputs. Failed outputs, empty predictions, and architecture-level refusals remain in the planned denominator.

CLIPSeg, GroundingDINO + SAM, OpenMask3D-style, Qwen3-VL-8B Direct, InternVL3.5-8B Direct, and Full SemBrick are evaluated on the current 6,144 test queries. MiniCPM-V-4.5 Direct and GLM-4.1V-9B Direct retain their previously reported aggregates over 7,401 queries. Those two rows are historical references, not newly run or paired comparisons on the test split. Their Invalid entries retain the historical returned-ID denominator; they must not be compared numerically with the current query-level Invalid metric.

\subsection{Metrics and output handling}
\label{sec:metrics}

For a GT set \(S_q\) and a predicted set \(\widehat{S}_q\), let \(t_q=|S_q\cap\widehat{S}_q|\), \(p_q=|\widehat{S}_q\setminus S_q|\), and \(n_q=|S_q\setminus\widehat{S}_q|\). The per-query metrics are

\begin{equation}
\label{eq:supp-3}
\operatorname{IoU}_q=\frac{t_q}{t_q+p_q+n_q}, \qquad
F_{1,q}=\frac{2t_q}{2t_q+p_q+n_q}.
\end{equation}

Macro IoU and Macro F1 average per-query scores over the declared scope: 6,144 test queries or the 901-query controlled subset. Micro F1 first sums \(t_q\), \(p_q\), and \(n_q\) over that scope. Success@0.5 is the fraction with \(\operatorname{IoU}_q\geq0.5\), and Exact requires \(\widehat{S}_q=S_q\). Coverage is the fraction of planned query keys with a returned record, including explicit failure records; it is not semantic success. Empty is the fraction with no valid predicted ID. Current Invalid is the fraction of queries whose raw output contains at least one ID outside the model's legal universe. Historical MiniCPM and GLM entries retain their earlier definition: illegal returned IDs divided by all raw returned IDs.

Predicted IDs are normalized as sets before overlap metrics are computed. Invalid IDs do not enter the predicted set and remain counted by Invalid. A timeout, parse failure, or missing prediction row is represented as an empty prediction for the corresponding GT query rather than being removed from aggregate metrics.

\subsection{Open-vocabulary projection baselines}
\label{sec:projection-baselines}

All three projection baselines receive the same query and five colored orthographic views: top, front, back, left, and right. Rendered cells retain brick-ID associations for view-to-brick projection and proposal crops. These methods do not receive SemBrick's BTE, candidate references, or validation records.

\begin{table*}[htbp]
\caption{Open-vocabulary projection baselines.}
\label{tab:projection-baselines}
\centering
\small
\begin{tabularx}{\textwidth}{@{}p{1.55in}YY@{}}
\toprule
Method & Visual prediction & Brick-ID recovery \\
\midrule
CLIPSeg + brick projection & CLIPSeg-RD64 dense query-conditioned masks & Aggregate mask scores over visible cells belonging to each brick \\
GroundingDINO + SAM + brick projection & Grounding DINO text-conditioned boxes followed by SAM masks & Aggregate the resulting per-view masks over visible brick cells \\
OpenMask3D-style + brick projection & Class-agnostic 3D brick proposals scored with query-to-crop CLIP similarity & Union the selected proposal memberships \\
\bottomrule
\end{tabularx}

\end{table*}

The OpenMask3D-style row follows a proposal-and-language-scoring design: custom structural proposals are rendered into masked view crops and scored with CLIP ViT-L/14 before selected memberships are returned as brick IDs. It does not use the official Mask3D point-cloud proposals or checkpoint; its results characterize this adaptation rather than official OpenMask3D performance.

\begin{table}[htbp]
\caption{Projection baseline settings.}
\label{tab:projection-settings}
\centering
\small
\begin{tabularx}{\linewidth}{@{}Y r@{}}
\toprule
Projection setting & Value \\
\midrule
Views & \begin{tabular}[t]{@{}r@{}}top, front, back,\\left, right\end{tabular} \\
Structural cell scale & 24 pixels \\
CLIPSeg mask threshold & 0.35 \\
Grounding DINO box / text threshold & 0.25 / 0.25 \\
SAM mask threshold & 0.35 \\
Brick or proposal score threshold & 0.25 \\
Maximum returned bricks & 16 \\
Minimum returned bricks & 1 \\
Maximum Grounding DINO boxes per view & 8 \\
Maximum OpenMask3D-style proposals selected & 8 \\
\bottomrule
\end{tabularx}

\end{table}

The model checkpoints are:
\begin{itemize}
  \item \path{CIDAS/clipseg-rd64-refined};
  \item \path{IDEA-Research/grounding-dino-tiny};
  \item \path{facebook/sam-vit-base}; and
  \item \path{openai/clip-vit-large-patch14}.
\end{itemize}
Aggregate results for the 6,144 current test queries are reported in Table~2 of the main paper.

\subsection{Direct VLM raw-ID grounding}

Each direct VLM receives one overview render, the semantic query, and flattened LDraw placement lines prefixed by stable brick IDs. A placement line contains the color code, transform, and raw LDraw part ID. The model is instructed to return a JSON list of brick IDs. These methods do not receive BTE, contact/support graphs, candidate references, validation, or graph execution.

\begin{table*}[t]
\caption{Direct VLM checkpoints.}
\label{tab:vlm-checkpoints}
\centering
\small
\begin{tabularx}{\textwidth}{@{}l Y@{}}
\toprule
Main-paper row & Model checkpoint \\
\midrule
Qwen3-VL-8B Direct & \path{Qwen/Qwen3-VL-8B-Instruct} \\
InternVL3.5-8B Direct & \path{OpenGVLab/InternVL3_5-8B-Instruct} \\
MiniCPM-V-4.5 Direct & \path{openbmb/MiniCPM-V-4_5} \\
GLM-4.1V-9B Direct & \path{zai-org/GLM-4.1V-9B-Thinking} \\
\bottomrule
\end{tabularx}

\end{table*}

The output adapter retains parsed IDs, out-of-universe IDs, empty responses, and parse status for every query. Evaluation follows the scope and metric definitions in Sections~\ref{sec:frozen-protocol} and~\ref{sec:metrics}; aggregate results appear in main-paper Table~2.

\subsection{Controlled-comparison design}
\label{sec:controlled-design}

All current controls use Qwen3-VL-8B with name-free inputs. The study comprises local main-protocol controls on 901 queries, evidence-composition controls under a separate factor protocol on the same queries, and paired processing stages on the full 6,144-query test set. Component effects are assessed within each protocol; the factor-protocol combined condition is distinct from main-protocol Full.

\paragraph{Relation to the original ablation.}
Main-paper Table~3 retains Direct raw-ID grounding and Qwen + image, no BTE from the original 7,401-query protocol, with Invalid measured per returned ID. Direct receives an image and ID-prefixed placement lines; no BTE uses the SemBrick query/output schema, image, and raw attributes without BTE, graph records, or candidates. These are archived references, not reruns on the current split. The remaining six rows use 901 queries and query-level Invalid: Full and its image/plain-record controls follow the main protocol, while the three evidence-composition rows follow the factor protocol.

The current Direct baseline is reported in main-paper Table~2. The plain-record and Raw Records controls vary serialization and evidence packages, respectively; neither replicates the original no-BTE pipeline. Table~\ref{tab:chain-results} instead compares processing stages from shared initial responses, as detailed in Section~\ref{sec:full-chain}.

\subsection{Visual evidence and local module controls}
\label{sec:module-controls}

\begin{table*}[t]
\caption{\textbf{Local module controls under the main protocol.} All rows use the same 200 test models and 901 queries. Each control changes the indicated component relative to Full; the graph controls remove particular channels rather than all graph-derived information.}
\label{tab:module-results}
\centering
\small
\setlength{\tabcolsep}{2.5pt}
\begin{tabular}{@{}p{2.65in}rrrrrrrr@{}}
\toprule
Method & Cov. & M-IoU & M-F1 & Micro F1 & S@0.5 & Exact & Empty & Invalid \\
\midrule
Full SemBrick & 1.0000 & 0.6556 & 0.7001 & 0.4362 & 0.6770 & 0.4872 & 0.0610 & 0.0000 \\
Full SemBrick w/o image & 1.0000 & 0.5351 & 0.5764 & 0.2986 & 0.5538 & 0.3885 & 0.1998 & 0.0000 \\
Full SemBrick with plain records & 1.0000 & 0.5961 & 0.6376 & 0.4121 & 0.6082 & 0.4451 & 0.1176 & 0.0000 \\
Full SemBrick with anonymous part IDs & 1.0000 & 0.6542 & 0.6978 & 0.4365 & 0.6792 & 0.4872 & 0.0710 & 0.0000 \\
Full SemBrick w/o explicit graph information & 1.0000 & 0.6404 & 0.6854 & 0.3786 & 0.6593 & 0.4772 & 0.0666 & 0.0000 \\
Full SemBrick w/o graph operations & 1.0000 & 0.6648 & 0.7100 & 0.3885 & 0.6848 & 0.4917 & 0.0577 & 0.0000 \\
Full SemBrick w/o graph-source candidates & 1.0000 & 0.6539 & 0.6949 & 0.3549 & 0.6704 & 0.4950 & 0.0710 & 0.0000 \\
Full SemBrick w/o raw part/color candidates & 1.0000 & 0.6644 & 0.7044 & 0.3934 & 0.7026 & 0.5039 & 0.0810 & 0.0000 \\
\bottomrule
\end{tabular}
\end{table*}

Table~\ref{tab:module-results} pairs Full with seven controls on the same 200 models and 901 queries. The interventions are:
\begin{itemize}
  \item \textbf{Without image:} remove images from all calls, retaining structural text and raw part codes.
  \item \textbf{Plain records:} retain the same field values but serialize them as ordinary records, changing both organization and token length.
  \item \textbf{Anonymous part IDs:} map raw part codes one-to-one within a model and invert the mapping before execution. Both this condition and Full already exclude catalog titles; this control tests identifiable raw codes.
  \item \textbf{Without explicit graph information:} remove explicit graph fields and the associated anchor recipes, retaining graph-source candidates and the graph-operation interface.
  \item \textbf{Without graph operations:} disable the specified graph-operation AST nodes, retaining graph facts and graph-source candidates.
  \item \textbf{Without graph-source candidates:} remove candidates from the designated graph families without backfilling them; other graph facts and operations remain.
  \item \textbf{Without raw part/color candidates:} remove the designated part/color candidate families without backfilling them; other raw attribute evidence remains.
\end{itemize}

Removing images reduces Macro IoU from 0.6556 to 0.5351; using plain records reduces it to 0.5961. Their paired confidence intervals exclude zero (Table~\ref{tab:paired-intervals}), supporting visual evidence and record organization within this interface. The other five Macro IoU difference intervals include zero at this evaluation scale.

Removing graph-source candidates reduces Micro F1 from 0.4362 to 0.3549, with a pointwise difference interval of $[-0.1458,-0.0006]$. Each graph control changes the specified channel while retaining the others; interval methodology is given in Section~\ref{sec:uncertainty}.

\subsection{Independent evidence-composition study}
\label{sec:evidence-composition}

\begin{table*}[t]
\caption{\textbf{Evidence composition on 901 queries.} All conditions share the image and legal ID universe under an independently frozen factor protocol. BTE Records denotes the record/anchor side $(R,H)$; the combined row is not the main-protocol Full system.}
\label{tab:evidence-composition}
\centering
\small
\setlength{\tabcolsep}{2.5pt}
\begin{tabular}{@{}p{2.1in}rrrrrrrr@{}}
\toprule
Method & Cov. & M-IoU & M-F1 & Micro F1 & S@0.5 & Exact & Empty & Invalid \\
\midrule
Image + IDs Only & -- & 0.0071 & 0.0121 & 0.0176 & -- & 0.0000 & -- & -- \\
Raw Records & 1.0000 & 0.4855 & 0.5489 & 0.3337 & 0.4939 & 0.2619 & 0.2064 & 0.0000 \\
BTE Records Only & 1.0000 & 0.1662 & 0.2160 & 0.1018 & 0.1432 & 0.0555 & 0.2997 & 0.0000 \\
Candidates Only & 1.0000 & 0.6566 & 0.7053 & 0.4436 & 0.6693 & 0.4761 & 0.0943 & 0.0000 \\
BTE Records + Candidates & 1.0000 & 0.5874 & 0.6370 & 0.3168 & 0.6027 & 0.4107 & 0.1354 & 0.0000 \\
\bottomrule
\end{tabular}
\par\smallskip
\begin{minipage}{\textwidth}\footnotesize
All available metrics are reported. Dashes denote metrics not available in the retained aggregate report for the base control; they are not zero scores.
\end{minipage}
\end{table*}

All five factor conditions share an image and the complete legal brick-ID universe. Image + IDs Only supplies this base interface. Raw Records adds raw structural records. BTE Records Only supplies record and anchor evidence $(R,H)$ without the candidate package. Candidates Only supplies candidates, while BTE Records + Candidates supplies both sides. The full BTE definition in the method is $(R,H,C)$, so ``BTE Records Only'' denotes a restricted evidence condition rather than the complete representation.

Candidates Only obtains 0.6566 Macro IoU, compared with 0.4855 for Raw Records and 0.0071 for the base control. Adding the record/anchor side yields 0.5874 Macro IoU and reduces Micro F1 from 0.4436 to 0.3168, with a paired Macro IoU difference interval of $[-0.0912,-0.0470]$. Thus, adding these records to candidates reduces performance under the factor protocol. This study varies evidence-package inclusion, whereas the main-protocol plain-record control varies serialization within Full.

\subsection{Paired full-chain comparison}
\label{sec:full-chain}

\begin{table*}[t]
\caption{\textbf{Paired processing stages on all 6,144 test queries.} Both rows start from the same saved initial responses. Full includes the subsequent validation, repair, and assignment chain; this comparison does not hold the total number of model calls fixed.}
\label{tab:chain-results}
\centering
\small
\setlength{\tabcolsep}{2.5pt}
\begin{tabular}{@{}p{2.1in}rrrrrrrr@{}}
\toprule
Method & Cov. & M-IoU & M-F1 & Micro F1 & S@0.5 & Exact & Empty & Invalid \\
\midrule
Qwen + image + BTE & 1.0000 & 0.6570 & 0.6988 & 0.2014 & 0.6743 & 0.5000 & 0.0762 & 0.0000 \\
Full SemBrick & 1.0000 & 0.6552 & 0.6966 & 0.3845 & 0.6727 & 0.4989 & 0.0633 & 0.0000 \\
\bottomrule
\end{tabular}
\end{table*}

Table~\ref{tab:chain-results} starts both stages from the same saved initial response for each of the 6,144 queries. Qwen + image + BTE includes initial selector/reference resolution and applicable graph operations. Full SemBrick adds the subsequent validation, repair, and assignment chain, including a possible repair call. The comparison measures this complete continuation; it does not isolate graph execution or match total inference cost.

Micro F1 increases from 0.2014 to 0.3845, and Empty falls from 0.0762 to 0.0633. Macro IoU decreases slightly from 0.6570 to 0.6552 and Exact from 0.5000 to 0.4989. The paired intervals for Micro F1 and Macro IoU are reported in Table~\ref{tab:paired-intervals}.

\subsection{Statistical uncertainty and execution records}
\label{sec:uncertainty}

\begin{table*}[t]
\caption{Reported paired 95\% confidence intervals. Each contrast is the first condition minus the second. All intervals are pointwise and are not corrected for multiple comparisons.}
\label{tab:paired-intervals}
\centering\small
\begin{tabularx}{\textwidth}{@{}Yllr@{}}
\toprule
Contrast & Protocol & Metric & 95\% interval \\
\midrule
Without image $-$ Full & Main, 901 & M-IoU & $[-0.1466,-0.0944]$ \\
Plain records $-$ Full & Main, 901 & M-IoU & $[-0.0812,-0.0379]$ \\
Without graph-source candidates $-$ Full & Main, 901 & Micro F1 & $[-0.1458,-0.0006]$ \\
Records + Candidates $-$ Candidates Only & Factor, 901 & M-IoU & $[-0.0912,-0.0470]$ \\
Full $-$ initial stage & Main, 6,144 & Micro F1 & $[0.1439,0.2211]$ \\
Full $-$ initial stage & Main, 6,144 & M-IoU & $[-0.0030,-0.0008]$ \\
\bottomrule
\end{tabularx}
\end{table*}

The 901-query controls use 5,000 paired bootstrap resamples with the model as the resampling unit, stratified by public size and input route. The full-test stage comparison uses 3,000 model-cluster resamples; both use seed 20261104. Intervals are pointwise 95\%, without multiple-comparison correction, and quantify sampling uncertainty for the frozen inference run rather than repeated-generation variability. All planned queries, including failures, remain in the analysis; runs are not selected by test performance.

The main-protocol audit covers 12,288 saved terminal records and 15,215 calls, with raw-response replay and frozen scoring on 6,144 queries. The 12 independent conditions comprise five factor controls and seven local controls, totaling 10,812 terminal records and 14,279 calls. These are execution-record counts over the stated query sets; input audits and replay are retained, and local controls are paired with the main-protocol Full subset.

\subsection{Initial-planning candidate oracle protocol}
\label{sec:oracle-protocol}

Main-paper Table~4 evaluates the same 901-query subset as the controlled analysis. For each query, the oracle pool is the deduplicated union of candidate references in the candidate-bank preview and query-related shortlist of Full SemBrick's frozen initial-planning prompt. It contains 62--128 candidates per query, with a mean of 87.68; it is neither a fixed 80-candidate pool nor the undisplayed full bank. Each reference resolves to its complete executor membership, not the potentially truncated member preview in the prompt.

Auditing all 901 frozen prompts confirmed matching candidate IDs, order, descriptions, and complete executor memberships between the oracle and Full's initial interface. Candidate regions also matched in 892 actual initial calls and 99 JSON retries. Nine queries were rejected before dispatch by the context limit; their frozen pools are included in the oracle analysis, and they remain in the 901-query denominator. Across 88 later repair calls, 62 queries received candidates outside their initial pools. These additional candidates came from the full executor bank and are excluded from the present oracle.

Let $D_q$ denote this frozen initial pool and $S_q$ the GT set. For $k\in\{1,2,3\}$, the oracle computes
\begin{equation}
\label{eq:displayed-oracle}
\max_{\substack{J\subseteq D_q\\1\leq |J|\leq k}}
\operatorname{IoU}\!\left(S_q,\bigcup_{j\in J}\sigma_j(A)\right),
\end{equation}
where $\sigma_j(A)$ is the full membership of candidate $j$. Single-candidate search visits every displayed candidate. For unions, optimality-preserving pruning removes zero-true-positive candidates, duplicate sets, and dominated candidates before exhaustively enumerating remaining pairs and triples. Search stops early only after attaining IoU~$1$. Enumeration counts were checked against the post-pruning combination counts for all queries marked as exhaustively completed. No greedy or truncated search is used.

These results quantify the exact optimum within each stated initial-pool and union-size restriction. They do not cover additional repair candidates, larger unions, or arbitrary programs in the full selector language. Final Full SemBrick provides a same-query inference reference; the difference does not isolate semantic selection from later repair, DSL expressiveness, parsing, or execution. Among the 663 queries exactly expressible by unions of at most three initial candidates, final Full is exact on 427 (64.40\%). This is the final-system Exact rate conditional on initial-candidate expressibility, not an isolated selector accuracy.

\subsection{Qualitative rendering protocol}
\label{sec:rendering}

Figures~3 and~4 of the main paper show archived qualitative runs, separate from the current quantitative protocols; their no-BTE condition corresponds to the original reference in Table~3. Predicted groups are recolored in copies of the source files, with the query, model, color mapping, and Blender preset fixed within each row. Missed targets retain their original color, extra selections receive the group color, and empty sets leave the assembly unchanged.

The fixed Blender preset uses four oblique views (\texttt{front\_left}, \texttt{front\_right}, \texttt{rear\_left}, and \texttt{rear\_right}), 650 by 650 pixel output, Eevee with 16 samples, an orthographic camera fitted to the assembly bounds, standard-resolution LDraw primitives, bevel width 0.25, \(0.18\,\mathrm{mm}\) inter-brick gaps, no floor, and a transparent render composited on RGB \((232,233,231)\) for overview sheets.

Additional qualitative rows follow the same protocol and show the projection baselines, direct VLM agents, the ablation settings, and Full SemBrick on identical assemblies and queries.

\section{Semantic editing applications}

\subsection{Edit execution}
\label{sec:edit-execution}

An editing command consumes the brick-ID set produced for a semantic group. Recoloring changes only the LDraw color field of the selected placement lines. Removal deletes the selected placement lines. Relocation applies one rigid translation to all selected placements so that their relative configuration is preserved. The edited assembly is written as a new LDraw/MPD file, parsed again, and rendered with the preset in Section~\ref{sec:rendering}.

\subsection{Prompts shown in Figure 5}

Figure~5 in the main paper contains the following file-level operations. In recoloring and removal prompts, the number before the target specifies the requested number of placements. In the relocation prompt, eight studs specifies the translation distance; the selected pilot group contains 11 placements.

\begin{table*}[p]
\caption{Semantic editing prompts and operations shown in Figure~5 of the main paper.}
\label{tab:editing-prompts}
\centering
\small
\begin{tabularx}{\textwidth}{@{}p{1.05in}Yp{0.75in}p{0.75in}@{}}
\toprule
Assembly & Prompt & Operation & Placements changed \\
\midrule
Ambulance & Turn 4 window-band bricks blue & Recolor & 4 \\
Ambulance & Remove 2 roof lights & Remove & 2 \\
Ambulance & Turn 2 medical-cross bricks red & Recolor & 2 \\
Ambulance & Remove 1 front grille part & Remove & 1 \\
Rotor aircraft & Turn 1 windscreen blue & Recolor & 1 \\
Rotor aircraft & Turn 3 landing-skid parts gray & Recolor & 3 \\
Rotor aircraft & Remove 1 nose probe & Remove & 1 \\
Rotor aircraft & Remove 2 tail-boom parts & Remove & 2 \\
Space vehicle & Turn 1 antenna red & Recolor & 1 \\
Space vehicle & Move the pilot 8 studs left and place it on the ground & Relocate & 11 \\
Space vehicle & Remove 2 rear thrusters & Remove & 2 \\
Space vehicle & Turn 2 side wings yellow & Recolor & 2 \\
\bottomrule
\end{tabularx}

\end{table*}

\begin{figure*}[p]
\centering
\includegraphics[width=\textwidth]{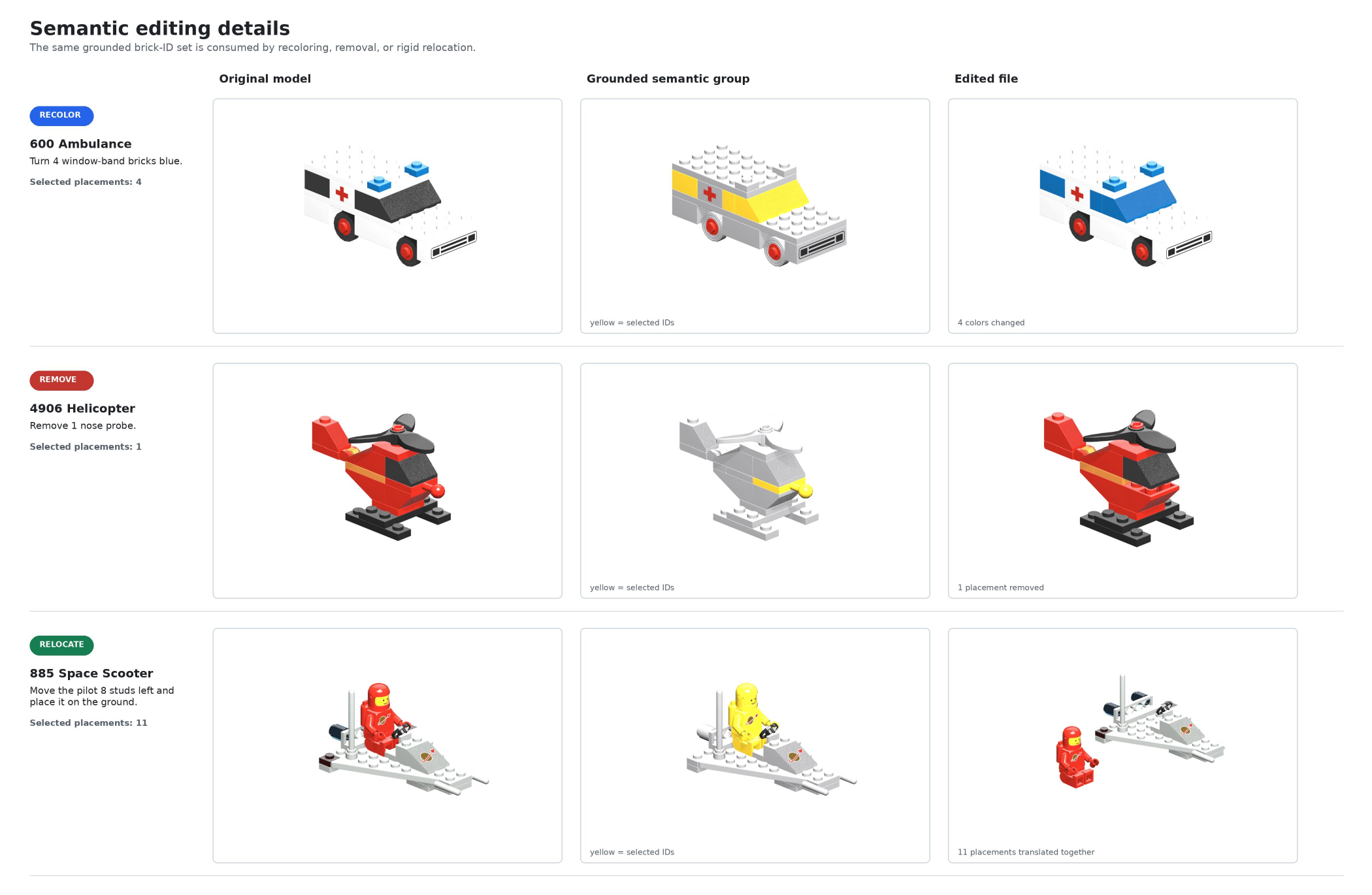}
\caption{Additional semantic editing views. Before/after views use the same source-file operations and render preset as Figure~5, with the prompt and selected semantic group shown beside each result.}
\label{fig:semantic-editing-details}
\end{figure*}

The semantic grouping view in each row supplies the brick IDs for all four edits; the operation uses these IDs directly. Figure~\ref{fig:semantic-editing-details} pairs selected groups with the corresponding file-level changes.

\section{Reproduction notes}

The implementation follows the parsing, BTE, planning, validation, and execution stages in Section~\ref{sec:supp-method}. BTE, graph records, and the candidate bank are computed once per assembly and reused across queries. Candidate resolution and deterministic execution run without a language model once the plan is fixed.

The reproducibility artifact packages these core modules together with recoloring, editing, and physical-validation code. It includes four self-contained LDraw examples, fixed planner outputs, expected assignments and renderings, a minimal geometry library, 61 unit tests, evidence-audit and assignment-comparison scripts, and a SHA-256 manifest. The fixed plans support exact execution comparisons, while pre-rendered views enable the core reproduction path without Blender. The artifact covers core-method reproduction; model weights, the full Anchor GT benchmark, external baselines, and the complete quantitative experiment workspace are outside its scope.

Optional Qwen3-VL commands for three examples use one overview image, BF16, greedy decoding at temperature 0, a 1,048,576-pixel image limit, and a 2,600-token output limit. These demonstration settings are separate from the test protocol's 700-token initial budget (Section~\ref{sec:frozen-protocol}). Packaged planner JSON provides the reference for deterministic smoke comparisons across software and hardware environments; newly generated model plans may differ.

\FloatBarrier
\section{Computational resources and execution cost}
\label{sec:computational-resources}

\subsection{Hardware and inference configuration}

The experiments used two AArch64 servers: A exposed two Ascend 910 NPU devices and B four, each with 64~GiB HBM. Counts refer to logical devices assigned to workers, with up to six used concurrently and no cross-server memory pooling. Post-run cgroup observations on 11 November 2026 recorded CPU quotas of 64 and 128 core equivalents and memory limits of 240 and 480~GiB for A and B, respectively; these describe the observed allocations.

Both servers used Python 3.11.15, PyTorch 2.10.0+cpu with torch-npu 2.10.0 for Ascend execution, Transformers 5.5.3, Tokenizers 0.22.2, and CANN 9.0.0. Each worker loaded one Qwen3-VL-8B-Instruct replica on one device, using BF16, SDPA attention, batch size 1, and 8 CPU threads. Decoding was greedy with \texttt{num\_beams=1} and seed 20261104, without cross-query prefix caching or trie constraints. No training or fine-tuning was performed.

Initial generation was capped at 700 tokens, with at most one 700-token JSON retry and one 520-token repair, yielding at most three generate calls per query. Inputs were not silently truncated. The combined input/output context was bounded by 262,144 tokens; calls with more than 131,072 input tokens used the frozen synchronous CPU KV-cache offloading route.

\subsection{Scheduling and attribution}

Server A completed 9,699 main-protocol tasks: 4,837 Full SemBrick tasks and 4,862 internal-policy controls, over a 122.02-hour elapsed interval including pauses and recovery. Server B completed 10,812 independent tasks across 12 conditions of 901 queries over 52.36 wall-clock hours; summed worker lifetimes were 209.34 hours, including loading, CPU processing, and I/O.

Server B subsequently contributed 1,347 main tasks. The final joint continuation completed 2,009 tasks over 10.05 hours with two workers on A and four on B. Workers claimed independent tasks from one queue, without cross-server model parallelism. These are observed scheduling durations rather than a controlled device-scaling comparison.

Table~\ref{tab:compute-origin} separates the two-server work from 1,242 main results reused from an earlier allocation. Call counts refer to outer \texttt{HF.generate} invocations.

\begin{table}[t]
\caption{Compute origin of the retained formal results. Time is cumulative host generation-call time; the earlier allocation is separate from the two-server subtotal.}
\label{tab:compute-origin}
\centering\small
\begin{tabularx}{\linewidth}{@{}Yrrr@{}}
\toprule
Compute origin & \shortstack[r]{Formal\\tasks} & \shortstack[r]{Generate\\calls} & \shortstack[r]{Host generation-\\call time (h)} \\
\midrule
Server A & 9,699 & 11,984 & 236.87 \\
Server B & 12,159 & 15,994 & 244.84 \\
Two-server subtotal & 21,858 & 27,978 & 481.72 \\
Earlier allocation, reused & 1,242 & 1,516 & 29.65 \\
\bottomrule
\end{tabularx}
\end{table}

\subsection{Workload and measurement scope}

Table~\ref{tab:compute-workload} summarizes the formal workloads, including the reused earlier results. Values in both cost tables retain the source report's precision; displayed components may not sum exactly to the reported totals. Tokens are accumulated over actual serialized calls, including native visual sequence positions, and repeated prefixes are counted again for retries or repairs. Formal task counts retain explicit zero-dispatch architectural refusals: 38 main tasks and 122 independent tasks had no initial generate call. The 901-query Full baseline was reused from the main run, and initial/final stage views share saved inference; neither was charged as a new run.

\begin{table*}[t]
\caption{Recorded execution cost by formal workload, including reused earlier results. Tokens include repeated calls and native visual sequence positions. Time is cumulative host generation-call time, not parallel wall-clock duration or total cluster-billing time.}
\label{tab:compute-workload}
\centering\small
\begin{tabularx}{\textwidth}{@{}Yrrrrr@{}}
\toprule
Workload & \shortstack[r]{Formal\\tasks} & \shortstack[r]{Generate\\calls} & \shortstack[r]{Input tokens\\(million)} & \shortstack[r]{Output tokens\\(million)} & \shortstack[r]{Host generation-\\call time (h)} \\
\midrule
Full SemBrick & 6,144 & 7,450 & 627.26 & 2.398 & 151.64 \\
Internal-policy control & 6,144 & 7,765 & 626.17 & 2.427 & 154.05 \\
Evidence composition (5 conditions) & 4,505 & 6,760 & 275.42 & 2.163 & 81.05 \\
Module ablations (7 conditions) & 6,307 & 7,519 & 585.49 & 2.406 & 124.63 \\
\midrule
Total, including reused results & 23,100 & 29,494 & 2,114.35 & 9.394 & 511.37 \\
\bottomrule
\end{tabularx}
\end{table*}

Generation-call time sums the recorded \path{host_infer_seconds_including_observer} intervals, including synchronization, generation, decoding, and input/cache observation. Loading, preprocessing, deterministic postprocessing, queueing, and I/O outside this interval are excluded. It is cumulative host time, distinct from device-kernel time, parallel wall-clock duration, and cluster billing.

\subsection{Verification overhead and accounting scope}

Execution-record counts and bootstrap settings are given in Section~\ref{sec:uncertainty}. The successful main input audit took 48.53 minutes; main replay/export and scoring took approximately 88.66 and 11.41 minutes. Independent input audit and replay took approximately 110.26 and 86.24 minutes. Except for the explicitly timed main audit, these are approximate stage wall-clock durations derived from completion markers. CPU verification used saved outputs without new generation calls; the separate offline candidate-oracle search is not included in these timings.

Additional overhead included a 35.57-minute unsuccessful CPU-audit attempt, rerun after environment correction without repeating model inference, and 12 checkpoint-loading events outside generation timing. Development validation comprised 96 calls: 82 on B and 14 reused smoke calls, excluded from the formal-test totals.

The tables report known formal-run costs, including recorded terminal failures and architectural refusals. Six interrupted attempts (two on A and four on the earlier allocation) have unknown token/time costs and are excluded rather than assigned zero. Development, external baseline runs, idle allocations, and other lifecycle costs are outside these totals.

\end{document}